\documentclass[letterpaper]{article} % DO NOT CHANGE THIS
\usepackage[preprint]{aaai2027} % arXiv preprint mode (suppresses AAAI copyright banner).
\usepackage[hyphens]{url}
\usepackage{graphicx}
\usepackage{natbib}
\usepackage{caption}
\usepackage{amsmath}
\usepackage{algorithm}
\usepackage{algorithmic}
\usepackage{booktabs}
\usepackage{multirow}
\usepackage{arydshln}
\usepackage{newfloat}
\usepackage{listings}

\DeclareCaptionStyle{ruled}{labelfont=normalfont,labelsep=colon,strut=off}
\floatstyle{ruled}
\newfloat{listing}{tb}{lst}{}
\floatname{listing}{Listing}

\newcommand{\FirstAffiliation}{Chongqing University}
\newcommand{\SecondAffiliation}{Singapore Management University}
\newcommand{\ThirdAffiliation}{The State Key Laboratory of Blockchain and Data Security, Zhejiang University}
\newcommand{\FourthAffiliation}{Department of Computer Science, University of Alberta}
\newcommand{\FifthAffiliation}{Nanjing University of Science and Technology}
\newcommand{\SixthAffiliation}{Macau University of Science and Technology}

\newcommand{\ProjectRepository}{https://github.com/ysy1166/DOVE-API}
\newcommand{\AuthorEmails}{wfsun@smu.edu.sg, mengy@cqu.edu.cn}

\newif\ifincludeacknowledgments
\includeacknowledgmentstrue
\newcommand{\AcknowledgmentsText}{This work was supported in part by the National Natural Science Foundation of China (No. 92682111 and No.
62372071), the Chongqing Technology Innovation and Application Development Project (No. CSTB2022TIAD-STX0007 and No. CSTB2023TIAD-STX0025), and in part by
the Fundamental Research Funds for the Central Universities under Grant
2023CDJKYJH013. This work was supported by the Open Research Fund of The State Key Laboratory of Blockchain and Data Security, Zhejiang University (No. A2616).}

\title{Beyond Correctness: Benchmarking and Improving API-Level Efficiency in LLM-Generated Code}

\author{
    Weifeng Sun\equalcontrib\textsuperscript{\rm 1,2,3},
    Siyao Yu\equalcontrib\textsuperscript{\rm 1},
    Jieke Shi\textsuperscript{\rm 2},
    Chengyan Ma\textsuperscript{\rm 2},
    Hongyan Li\textsuperscript{\rm 1},\\
    Zhou Yang\textsuperscript{\rm 4},
    Quanjun Zhang\textsuperscript{\rm 5},
    Rubing Huang\textsuperscript{\rm 6},
    David Lo\textsuperscript{\rm 2},
    Meng Yan\corresponding\textsuperscript{\rm 1}
}
\affiliations{
    \textsuperscript{\rm 1}\FirstAffiliation\quad
    \textsuperscript{\rm 2}\SecondAffiliation\\
    \textsuperscript{\rm 3}\ThirdAffiliation\\
    \textsuperscript{\rm 4}\FourthAffiliation\quad
    \textsuperscript{\rm 5}\FifthAffiliation\\
    \textsuperscript{\rm 6}\SixthAffiliation\\
    \AuthorEmails
}

\begin{document}

\maketitle
\thispagestyle{plain}

\begin{abstract}

Large language models (LLMs) have made substantial progress in code generation, yet functionally correct programs may still incur considerable runtime and memory overhead. 
Existing studies primarily examine inefficiencies arising from algorithmic and data-structure choices, leaving API selection underexplored as a distinct performance factor.
Moreover, the relative efficiency of functionally equivalent APIs may vary with input characteristics, requiring evaluation under controlled, task-specific workloads.
We introduce \textsc{EffiAPI}, an executable benchmark for evaluating API efficiency in LLM-generated code.
Constructed from real-world performance discussions on Stack Overflow, \textsc{EffiAPI} contains 2,436 tasks in which the surrounding execution context is fixed and performance differences primarily arise from localized API choices.
Across 17 proprietary, open-weight, general-purpose, and code-specialized LLMs, our study reveals that, among functionally correct solutions, 25.8\% are significantly slower and 29.2\% consume significantly more peak traced Python memory than their human-written references.
To mitigate this inefficiency, we propose \textsc{DOVE-API}, an execution-guided framework that explores alternative API implementations and distills validated transformations, applicability conditions, and failure modes into an evolving natural-language skill.
Across five backbone LLMs and six baselines, \textsc{DOVE-API} outperforms every baseline on average across backbones, with relative gains of at least 17.4\% in runtime $\mathrm{OverallEff}$ and 14.7\% in memory $\mathrm{OverallEff}$.
% Code and artifacts are available at \url{https://XXXX/}

\end{abstract}

\begin{links}
\textbf{Code} --- \expandafter\url\expandafter{\ProjectRepository}
\end{links}

\section{Introduction}

Large language models (LLMs) have made substantial progress in code generation, with state-of-the-art models increasingly capable of producing functionally correct programs across diverse tasks~\cite{chen2021evaluating,nijkamp2023codegen}.
However, functional correctness does not necessarily imply computational efficiency.
Recent evidence shows that even functionally correct LLM-generated programs often incur higher runtime and memory costs than human-written solutions~\cite{niu2024evaluating,huang2024effibench,qing2025effibenchx,HowEfficientisLLM-GeneratedCode,Mercury:ACodeEfficiencyBenchmark}.
In response, existing studies have examined efficiency from the perspective of implementation-level decisions, including the choice of algorithms and data structures, and code organization.

\begin{figure}[t]
\centering
\includegraphics[width=0.85\columnwidth]{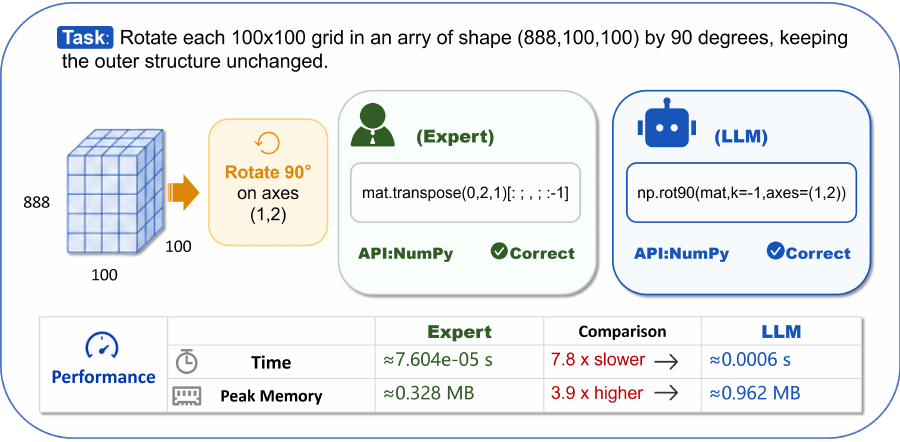}
% \vspace{-0.5cm}
\caption{A motivating example of API-level inefficiency.}
\label{fig:motivation}
% \vspace{-0.7cm}
\end{figure}

However, these implementation-level factors do not fully account for the efficiency gap. 
In practice, developers rarely implement common operations entirely from scratch; instead, they rely extensively on library APIs for tasks such as array manipulation, data-frame processing, and numerical computation. 
Meanwhile, functionally equivalent APIs or API compositions may exhibit substantially different efficiency depending on input characteristics and workload conditions, such as data size and distribution.
Figure~\ref{fig:motivation} illustrates this effect under a representative workload. Given an array of shape $(888,100,100)$, both implementations correctly rotate each grid by $90^\circ$, but the human-written solution uses axis transposition and slicing, whereas the LLM-generated solution relies on the more general \texttt{np.rot90} routine. Under this workload, the latter incurs higher execution and memory overhead, being approximately $7.8\times$ slower.
This example highlights that LLMs may select API implementations that are suboptimal for the given task context, motivating the following question: \emph{\textbf{How efficiently do LLMs select APIs under task-specific execution contexts?}}

A systematic investigation of this question requires the performance effects of API selection to be distinguished from other implementation factors. Existing benchmarks, however, provide limited support for such analysis. Correctness-oriented benchmarks evaluate whether programs pass their test cases~\cite{chen2021evaluating,austin2021program}, whereas efficiency-oriented benchmarks assess the runtime and memory consumption of complete code implementations~\cite{huang2024effibench,qing2025effibenchx,ECCO,COFFE}. 
In both settings, API usage is entangled with variations in algorithms, data structures, and control flow, preventing its independent contribution to program efficiency from being assessed.
Meanwhile, prior research on API performance has primarily examined human-written code and transformations mined from software repositories~\cite{tao2021speeding,selakovic2016performance}.
Consequently, existing benchmarks cannot isolate or quantify the contribution of API selection to the efficiency of LLM-generated code.

\textbf{New Benchmark.}
To enable a systematic study of API selection efficiency, we construct \textsc{EffiAPI}, the first executable benchmark for evaluating API-level
efficiency in LLM-generated code.
Built from real-world API performance discussions on Stack Overflow, \textsc{EffiAPI} comprises 2,436 executable tasks in which performance differences arise from alternative API choices rather than algorithmic design. 
Each task includes a natural-language programming prompt, an executable evaluation template, a correctness validator, and a developer-provided reference implementation extracted from the source discussion. 
We retain each reference implementation only if it executes successfully and passes correctness validation under the task-specific workload.
Rather than assuming global optimality, we use these implementations as validated real-world baselines for assessing whether LLM-generated alternatives achieve further runtime or memory improvements.
% This design enables the joint evaluation of functional correctness, runtime, and peak memory consumption under a unified execution protocol.

\textbf{Comprehensive LLM Evaluation.}
Using \textsc{EffiAPI}, we evaluate 17 proprietary, open-weight, general-purpose, and code-specialized LLMs and obtain three key findings.
\textbf{(1) \textit{API-Level Attribution}.}
Even after fixing the task-specific workload, algorithmic structure, and surrounding execution context, 25.8\% of functionally correct implementations are significantly slower and 29.2\% consume significantly more peak traced Python memory than their human-written references. 
The corresponding average overheads reach $3.94\times$ and $2.21\times$, respectively, establishing localized API selection as an independently measurable source of inefficiency in LLM-generated code.
\textbf{(2) \textit{Correctness--Efficiency Decoupling}.}
The observed regressions occur exclusively among functionally correct implementations, demonstrating that passing correctness validation does not ensure efficient API usage.
\textbf{(3) \textit{Cross-Model Persistence and Metric Asymmetry}.} 
API-level inefficiency persists across model families, access settings, and specialization types, with no consistent monotonic improvement as model scale increases. Moreover, runtime and memory exhibit systematically different improvement patterns, indicating that they capture distinct aspects of API efficiency.
Unlike whole-program benchmarks that only reveal aggregate performance gaps, \textsc{EffiAPI} localizes each observed difference to a concrete API implementation under a fixed workload, providing execution-grounded evidence for targeted diagnosis and optimization.

\textbf{Effective Optimization Framework.}
Motivated by these findings, we propose \textsc{DOVE-API} (\emph{Dual-Level Online Verification and Experience Distillation for API optimization}), an online framework for improving API efficiency through execution-grounded cross-task learning.
Its novelty lies in a dual-level verification mechanism that governs both implementation selection and skill evolution. 
At the \textit{task level}, alternative API implementations are executed and selected according to functional correctness, runtime, and peak memory. 
Their successful, regressive, and incorrect traces are then distilled into transferable skill revisions that capture effective transformations, applicability conditions, and failure modes. 
At the \textit{skill level}, each revision is deployed only when replay on previously observed tasks confirms aggregate improvement under an explicit regression constraint.
\textsc{DOVE-API} follows an online test-then-update protocol: each task is evaluated before its trace enters the evolution process, so the resulting experience can influence only subsequent tasks. 
Expected outputs and human-written references are withheld from both the code-generation and skill-editing LLMs. 
Experimental results show that, 
on the five-model macro-average, \textsc{DOVE-API} outperforms all six competing baselines, with relative gains of $17.4\%$--$205.5\%$ in runtime $\mathrm{OverallEff}$ and $14.7\%$--$189.0\%$ in memory $\mathrm{OverallEff}$. 
Overall, it achieves the best result in 16 of the 20 model-metric combinations.

Our main contributions are summarized as follows:
\begin{itemize}

\item \textbf{\textit{A Controlled Benchmark for API-Level Efficiency.}}
We introduce API selection efficiency as a distinct evaluation dimension for LLM-generated code and construct \textsc{EffiAPI}, the first executable benchmark for its controlled evaluation. \textsc{EffiAPI} contains 2,436 tasks derived from real-world API performance discussions and isolates localized API choices under fixed, task-specific workloads, supporting joint evaluation of functional correctness, runtime, and peak memory.

\item \textbf{\textit{A Fine-Grained Empirical Study.}}
We systematically evaluate 17 proprietary, open-weight, general-purpose, and code-specialized LLMs. The results establish inefficient API selection as an independently measurable source of performance degradation: functionally correct implementations frequently remain slower or more memory intensive than their human-written references, and this limitation persists across model families and scales.

\item \textbf{\textit{A Dual-Level Online Optimization Framework.}}
We propose \textsc{DOVE-API}, an execution-grounded framework that combines task-level verification of API alternatives with replay-gated evolution of transferable optimization knowledge. By distilling successful, regressive, and incorrect execution traces and admitting skill updates under an explicit regression constraint, \textsc{DOVE-API} consistently outperforms six competitive baselines while preserving functional correctness.

\end{itemize}

\begin{figure*}[t]
\centering
\includegraphics[width=0.8\linewidth]{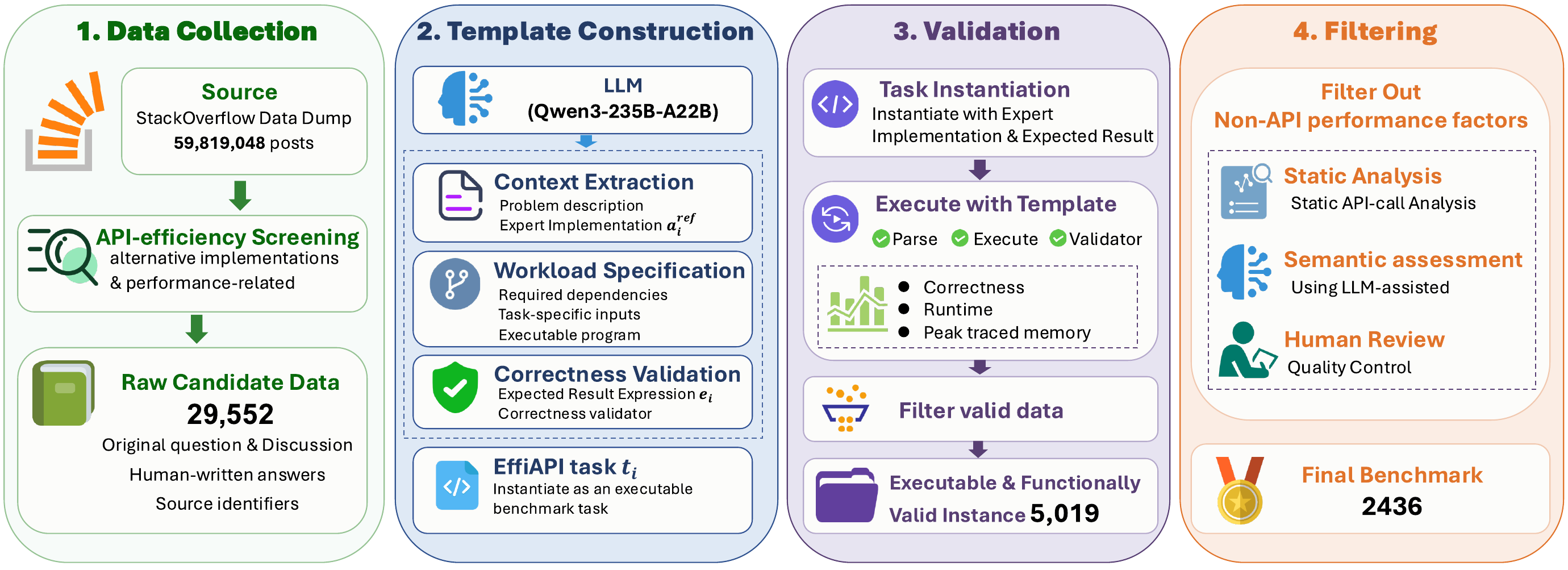}
\caption{Overview of the \textsc{EffiAPI} construction pipeline, including data collection, executable template construction, validation, and API-focused filtering.}
\label{fig:pipline}
\end{figure*}

\section{Related Work}

\paragraph{Efficiency of LLM-generated code.}
Existing code-generation benchmarks primarily evaluate functional correctness~\cite{chen2021evaluating,austin2021program}. More recent efforts have extended this evaluation to runtime and memory efficiency~\cite{niu2024evaluating,huang2024effibench,qing2025effibenchx}. However, these benchmarks assess complete program generation, where algorithm optimization, control flow, data structures, and API usage jointly influence efficiency. In contrast, \textsc{EffiAPI} isolates API-level efficiency by fixing the surrounding program context and restricting generation to a localized answer slot.

\paragraph{API optimization and performance.}
API optimization can substantially affect program efficiency, even among functionally equivalent implementations~\cite{selakovic2016performance,azad2023empirical}. Prior studies have mined developer discussions and software repositories to identify alternative implementations and recommend more efficient API replacements~\cite{tao2021speeding}. These approaches primarily address human-written code and typically formulate optimization as static substitution. In contrast, \textsc{EffiAPI} examines API choices in LLM-generated code and leverages execution feedback to evaluate context-dependent implementations beyond predefined replacements.

\paragraph{Feedback-Driven and Evolving Agents.}
Self-Refine and Reflexion improve individual outputs through iterative
feedback without updating model parameters
~\cite{madaan2023selfrefine,shinn2023reflexion}. More recent approaches
accumulate execution experience into reusable skills. Trace2Skill aggregates
trajectory-level lessons into transferable skill documents
~\cite{ni2026trace2skilldistilltrajectorylocallessons}, while SkillOpt
optimizes skill text through bounded edits and validation-based update
optimization~\cite{yang2026skilloptexecutivestrategyselfevolving}.

\textsc{DOVE-API} differs in both its feedback signal and evolution
protocol. It formulates API optimization as a two-level, execution-grounded process: task-level exploration selects functionally correct API
implementations using measured runtime and memory, while skill-level evolution distills successful, regressive, and incorrect candidates together with their workload-dependent applicability conditions. Candidate skill updates are admitted when replay on previously observed tasks improves aggregate optimization performance under an explicit regression constraint.
This design couples localized API exploration with regression-controlled online skill evolution, rather than optimizing generic task alone.

%===============主要内容================
%=======benchmark=======
%指标是需要的
\section{The \textsc{EffiAPI} Benchmark Construction}
\label{sec:benchmark}

This section describes the construction of the \textsc{EffiAPI} benchmark, including task formulation, data collection, executable template construction, and validation. Figure~\ref{fig:pipline} summarizes the overall pipeline.

% By restricting generation to a designated answer slot while fixing the surrounding execution context, \textsc{EffiAPI} enables controlled and fair comparisons of alternative API-level implementations.

\paragraph{Task Formulation.}
Each \textsc{EffiAPI} task is represented as $\tau_i (H_i,e_i,a_i^{\mathrm{ref}})$, where $H_i$ is a self-contained executable template, $e_i$ is the expected output for the task-specific input, and $a_i^{\mathrm{ref}}$ is the human-written API implementation. 
The template specifies the task, execution context, correctness validation, and efficiency measurement, with designated slots for the candidate implementation and expected output.
We retain $a_i^{\mathrm{ref}}$ as a human-written efficiency reference for assessing whether an LLM-generated implementation can further reduce runtime or memory usage without sacrificing functional correctness. 
During evaluation, the candidate implementation and $e_i$ are inserted into their respective slots, after which the instantiated template validates the output and records runtime and peak traced Python memory usage.

\paragraph{Data Collection.}
We collect approximately 60 million Stack Overflow posts published through 2024 and, following Tao et al.~\shortcite{tao2021speeding}, mine candidate API transformation pairs discussed in the context of performance optimization. This process yields 29,552 candidate instances, each retaining the initial question, discussion context, human-written answer, and source metadata for traceability.

\paragraph{Template Construction.}
For each candidate instance, we provide Qwen3-235B-A22B~\cite{qwen3technicalreport} with the original Stack Overflow discussion and its associated human-written implementation. The model synthesizes a self-contained executable task containing a concise problem description, required dependencies, task-specific workload construction, an expected output, and a correctness validator. Performance-relevant input characteristics explicitly stated in the source discussion, such as data type, size, shape, sparsity, and distribution, are preserved whenever available. The human-written implementation is used to instantiate the target computation and validate the synthesized task.

We then convert the executable task into a controlled code-generation template by replacing the target implementation and expected output with \texttt{<ANSWER\_FILL>} and \texttt{<EXPECTED\_FILL>}, respectively. During code generation, the model receives the task description and template with only \texttt{<ANSWER\_FILL>} exposed. During evaluation, the generated implementation and stored expected output are restored to their corresponding slots. This design fixes the workload and surrounding execution context while restricting generation to a single localized implementation.
% The resulting template therefore provides a fixed executable context, a localized answer slot, task-specific correctness validation, and standardized efficiency measurement.

\paragraph{Validation and Filtering.}
We retain 5,019 instances that parse successfully, terminate normally, and pass the task-specific validator. We then exclude tasks whose measured performance differences are not primarily attributable to API selection, using static API-call analysis, LLM-assisted semantic assessment, and manual verification. The resulting \textsc{EffiAPI} benchmark contains 2,436 executable tasks.

% Each template reports functional correctness, runtime, and peak memory usage. Correctness is verified using the embedded task-specific validator. Runtime is measured with a high-resolution monotonic clock over $R$ repeated executions, while peak memory is recorded using \texttt{tracemalloc}. We set $R=10$ for most tasks and use larger values, such as $10{,}000$, for short-running operations to reduce measurement variability. Input construction and output validation are excluded from the timed region; further execution details are provided in the experimental setup.

% We first execute each template with its human-written reference implementation and expected output, retaining 5,019 instances that parse successfully, execute, and pass validation. We then remove tasks whose performance differences are primarily attributable to factors other than API optimization. This stage combines static API-call analysis, LLM-assisted semantic assessment of API-level efficiency, and manual inspection. After validation and filtering, the final benchmark contains 2,436 tasks.

%===========================================
%==================实证研究===================
\section{Empirical Study}
\label{sec:empirical}
Based on \textsc{EffiAPI}, we conduct an empirical study to characterize the API-level efficiency of LLM-generated implementations relative to human-written references under matched task-specific workloads. 
% For each model--task pair, both implementations are evaluated under the same executable template and environment in terms of runtime and peak memory. 
% An LLM-generated implementation is considered superior only if it reduces the corresponding metric by at least $5\%$ and the reduction is statistically significant at the $95\%$ confidence level ($p<0.05$).

\subsection{Experimental Setup}

\paragraph{Models and Generation.}
We evaluate 17 LLMs~\cite{Qwen2.5-Coder,qwen3coder480,gpt4omini2024,gpt52_2025,gemmateam2025gemma3technicalreport,gemini2flash2025,gemini3flash2025,codellama,llama4scout2025,deepseekai2025deepseekv3technicalreport,deepseekcoderlargelanguagemodel,phi4technicalreport} listed in Table~\ref{tab:efficiency-results}, spanning proprietary, open-weight, general-purpose, and code-specialized models, with parameter scales ranging from 7B to large mixture-of-experts architectures.

% We fix dependency versions and compare each generated implementation with its
% human-written reference under identical inputs, repetition counts, and
% measurement instrumentation. Input construction and output validation are
% excluded from the measured region. Before spawning evaluation workers, we
% preload most libraries used by the benchmark into the sandbox environment.
% The \texttt{fork} start method allows workers and execution processes to
% inherit the loaded modules, avoiding repeated library initialization across
% executions.Each run is executed in a fresh child process and terminated upon completion
% to prevent cross-run state leakage. We isolate evaluation CPUs from ordinary
% workloads using the cgroups v2 \texttt{cpuset} controller, pin each worker to
% a distinct logical CPU, and restrict numerical libraries to one thread. Each
% run has a $120$-second timeout and a process-tree RSS limit. Runtime is
% recorded using a high-resolution monotonic timer, while \texttt{tracemalloc}
% measures peak traced Python memory within the measured region. For each task,
% the generated and reference implementations are executed consecutively in
% each of $30$ rounds under the same worker and CPU affinity to reduce the
% influence of temporal variation in system load.

\paragraph{Execution Protocol.}
We fix dependency versions and compare each generated implementation with its human-written reference under identical inputs, repetition counts, and measurement instrumentation. Each run executes in a fresh process that is terminated upon completion to prevent cross-run state leakage. To reduce resource contention, evaluation workers are pinned to dedicated logical CPUs, and numerical libraries are restricted to a single thread. Each run is limited to $120$ seconds. Runtime is measured using a high-resolution monotonic timer, while \texttt{tracemalloc} records peak traced Python memory; input construction and output validation are excluded from the measured region. 
For each task, we conduct 30 measurement rounds, executing the generated and reference implementations consecutively on the same worker and CPU affinity to mitigate temporal variation in system load.

\begin{table}[!t]
\centering
\small
\setlength{\tabcolsep}{1pt}
\begin{tabular}{@{}lccccc@{}}
\toprule
Model
& Correct
& \multicolumn{2}{c}{OverallEff}
& \multicolumn{2}{c}{CondEff} \\
\cmidrule(lr){3-4}
\cmidrule(lr){5-6}
& (\%)
& \shortstack{Time\\(\%)}
& \shortstack{Memory\\(\%)}
& \shortstack{Time\\(\%)}
& \shortstack{Memory\\(\%)} \\
\midrule
Qwen2.5-Coder-7B      & 61.4 &  6.6 & 11.0 & 10.7 & 17.9 \\
Qwen2.5-Coder-14B     & 69.9 &  8.9 & 13.5 & 12.7 & 19.3 \\
Qwen2.5-Coder-32B     & 68.7 &  8.6 & 13.0 & 12.5 & 18.9 \\
\hdashline
Qwen3-8B              & 57.8 &  6.8 & 10.9 & 11.8 & 18.9 \\
Qwen3-14B             & 66.9 &  7.7 & 12.8 & 11.5 & 19.1 \\
Qwen3-32B             & 70.3 &  8.8 & 15.0 & 12.5 & 21.3 \\
Qwen3-Coder-480B-A35B & 75.5 & 15.4 & 16.2 & 20.4 & 21.5 \\
\hdashline
GPT-4o-mini           & 68.5 &  9.5 & 14.0 & 13.9 & 20.4 \\
GPT-5.2               & 75.9 & 15.3 & 16.5 & 20.2 & 21.7 \\
\hdashline
Gemma-3-12B           & 53.2 &  7.0 &  9.7 & 13.2 & 18.2 \\
Gemini-2-Flash        & 74.7 &  9.5 & 13.9 & 12.7 & 18.6 \\
Gemini-3-Flash        & 76.6 & 15.5 & 16.6 & 20.2 & 21.7 \\
\hdashline
CodeLlama-34B         & 46.9 &  5.7 &  8.4 & 12.2 & 17.9 \\
Llama-4-Scout-17B-16E & 65.1 &  11.8 & 12.7 & 18.1 & 19.5 \\
\hdashline
DeepSeek-Chat-V3-0324 & 75.3 & 13.9 & 15.9 & 18.5 & 21.1 \\
DeepSeek-Coder-33B    & 59.4 &  7.1 & 10.8 & 12.0 & 18.2 \\
\hdashline
Phi-4                 & 60.9 &  8.0 & 11.6 & 13.1 & 19.0 \\
\bottomrule
\end{tabular}
% \begin{minipage}{\linewidth}\scriptsize\raggedright C\&E-T and C\&E-M denote the percentages of all tasks that are both functionally correct \\ and significantly more efficient in runtime and memory, respectively. 
% T$\mid$C and M$\mid$C denote \\ the corresponding efficiency rates conditioned on functional correctness.
% \end{minipage}
\normalsize
\caption{Functional correctness and API-efficiency results.}
\label{tab:efficiency-results}
\end{table}

\begin{figure*}[t]
\centering
\includegraphics[width=0.8\linewidth]{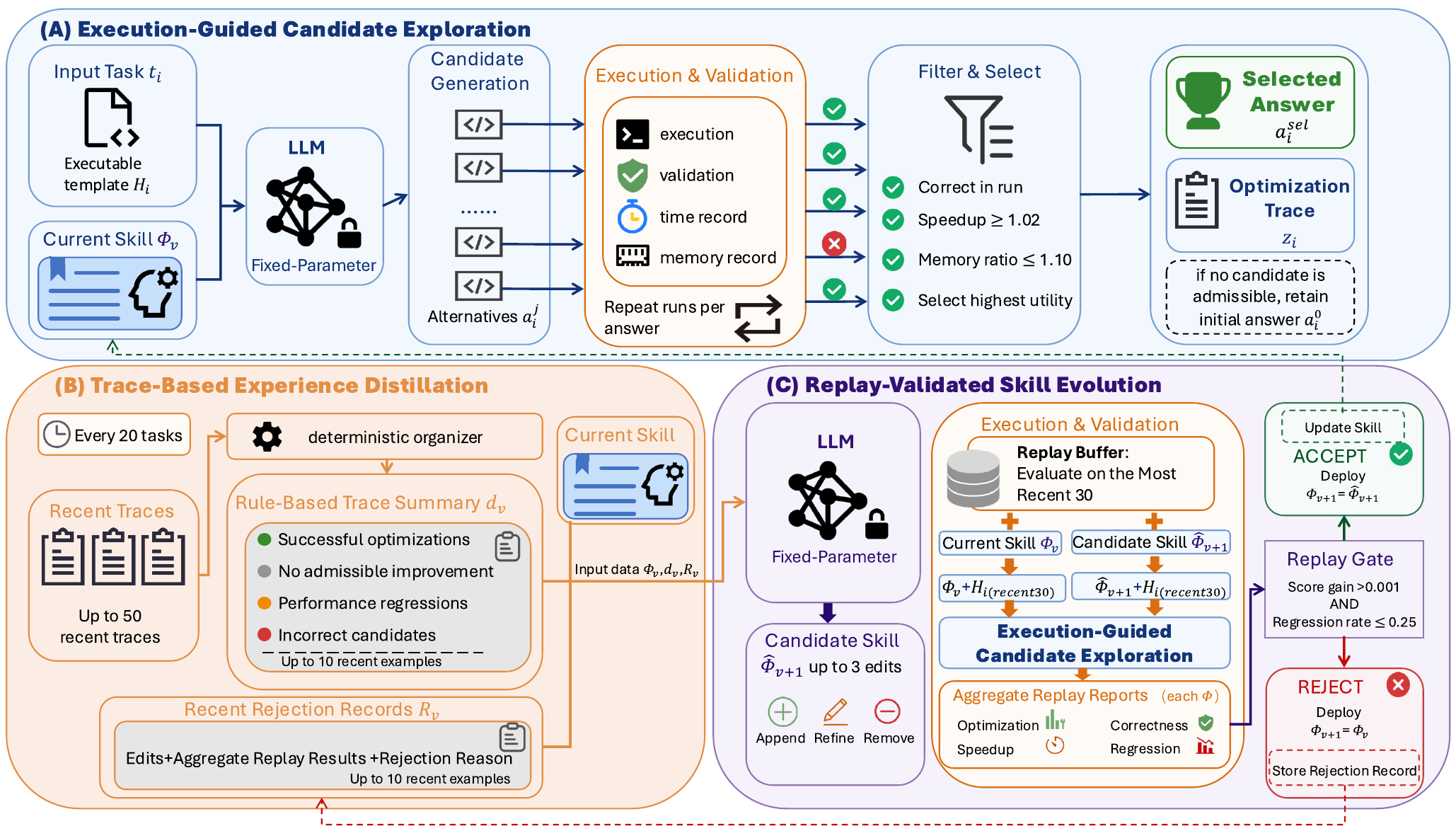}
\caption{Overview of \textsc{DOVE-API}. The framework iteratively (A) explores and execution-validates alternative API implementations, (B) distills successful and failed traces into transferable skill revisions, and (C) deploys a candidate skill only when replay validation confirms aggregate improvement under a regression constraint.}
\label{fig:benchmark}
\end{figure*}

\paragraph{Evaluation Metrics and Statistical Analysis.}
Let $\mathcal{D}$ denote the benchmark task set and
$\mathcal{C}_m\subseteq\mathcal{D}$ the tasks for which model $m$ generates an
implementation that executes successfully and passes the task-specific
validator. Functional correctness is defined as
\begingroup
\small
\begin{equation}
\mathrm{Correct}_m
=
\frac{|\mathcal{C}_m|}{|\mathcal{D}|}
\times 100\%.
\end{equation}
\endgroup

For each task in $\mathcal{C}_m$, we independently preprocess the 30 runtime and peak-memory measurements collected from the generated and human-written implementations. 
We remove invalid values and upper-tail outliers using the modified median absolute deviation (MAD) criterion~\cite{iglewicz1993volume}. 
Measurements with a modified MAD score greater than $3.5$ are discarded. 
When the MAD is zero and the median is positive, we remove values exceeding ten times the median.
A task is eligible for metric computation only if both implementations retain at least 20 valid measurements; the resulting set is denoted by $\mathcal{E}_m^d$.
For each eligible task, we compare the two measurement distributions using a
two-sided Mann--Whitney $U$ test~\cite{mann1947test}. We apply the
Benjamini--Hochberg correction separately for each model and metric to control
the false discovery rate across tasks
~\cite{benjamini1995controlling}, yielding an adjusted $p$-value $q_i^d$.
We quantify the relative reduction in median runtime or peak memory as
\begingroup
\small
\begin{equation}
\Delta_i^d
=
\frac{
\operatorname{median}(X_i^{\mathrm{ref},d})
-
\operatorname{median}(X_i^{\mathrm{LLM},d})
}{
\operatorname{median}(X_i^{\mathrm{ref},d})
}.
\end{equation}
\endgroup
A positive value indicates that the generated implementation has a lower
median measurement than the reference. We define the set of significantly
more efficient tasks as
\begingroup
\small
\begin{equation}
\mathcal{I}_m^d
=
\left\{
i\in\mathcal{E}_m^d
\mid
q_i^d<0.05
\land
\Delta_i^d>0
\right\}.
\end{equation}
\endgroup

We report two complementary efficiency rates. The \emph{\textbf{overall
correct-and-efficient rate}} measures the proportion of all benchmark tasks for which the generated implementation is both functionally correct and significantly more efficient:
\begingroup
\small
\begin{equation}
\mathrm{OverallEff}_m^d
=
\frac{|\mathcal{I}_m^d|}
{|\mathcal{D}|}
\times 100\%.
\end{equation}
\endgroup
The \emph{\textbf{conditional efficiency rate}} measures the proportion of functionally
correct implementations that are also significantly more efficient:
\begingroup
\small
\begin{equation}
\mathrm{CondEff}_m^d
=
\frac{|\mathcal{I}_m^d|}
{|\mathcal{C}_m|}
\times 100\%.
\end{equation}
\endgroup
For $d=T$ and $d=M$, these metrics are reported under runtime and memory,
respectively.

\begin{table*}[!t]
\centering
\begingroup
\small
\setlength{\tabcolsep}{2.5pt}
\begin{tabular}{@{}l*{20}{c}@{}}
\toprule
Model & \multicolumn{4}{c}{Qwen3-Coder} & \multicolumn{4}{c}{Gemini-3-Flash} & \multicolumn{4}{c}{Llama-4} & \multicolumn{4}{c}{DeepSeek-V3} & \multicolumn{4}{c}{GPT-5.2} \\
\cmidrule(lr){2-5}\cmidrule(lr){6-9}\cmidrule(lr){10-13}\cmidrule(lr){14-17}\cmidrule(lr){18-21}
Method & \multicolumn{2}{c}{OverallEff} & \multicolumn{2}{c}{CondEff} & \multicolumn{2}{c}{OverallEff} & \multicolumn{2}{c}{CondEff} & \multicolumn{2}{c}{OverallEff} & \multicolumn{2}{c}{CondEff} & \multicolumn{2}{c}{OverallEff} & \multicolumn{2}{c}{CondEff} & \multicolumn{2}{c}{OverallEff} & \multicolumn{2}{c}{CondEff} \\
 & T & M & T & M & T & M & T & M & T & M & T & M & T & M & T & M & T & M & T & M \\
\midrule
Direct & 15.4 & 16.2 & 20.4 & 21.5 & 15.5 & 16.6 & 20.2 & 21.7 & 11.8 & 12.7 & 18.1 & 19.5 & 13.9 & 15.9 & 18.5 & 21.1 & 15.3 & 16.5 & 20.2 & 21.7 \\
Multi-Prompt & 12.0 & 14.3 & 16.1 & 19.2 & 15.7 & 16.1 & 20.7 & 21.3 & 11.0 & 11.9 & 19.3 & 20.9 & 14.5 & 16.1 & 19.8 & 22.0 & 13.7 & 17.1 & 18.5 & 23.1 \\
CoT & 13.4 & 14.8 & 19.5 & 21.6 & 7.1 & 6.7 & 19.1 & 18.1 & 7.3 & 7.4 & 19.1 & 19.4 & 12.4 & 14.4 & 17.8 & 20.6 & 8.7 & 9.0 & 20.2 & 20.9 \\
Self-Refine & 22.5 & 23.4 & 31.3 & 32.5 & 37.9 & \textbf{38.1} & 47.8 & 48.0 & 13.7 & 15.0 & \textbf{25.6} & 28.0 & 23.5 & 24.7 & 33.3 & 35.0 & 29.7 & 30.6 & 40.5 & \textbf{41.7} \\
Effi-Learner & 24.8 & 26.3 & 32.5 & 34.5 & 33.0 & 31.4 & 48.5 & 46.1 & 14.0 & 15.1 & 24.2 & 26.1 & 25.2 & 26.1 & 33.7 & 34.9 & 29.7 & 30.5 & 39.2 & 40.3 \\
SkillPro & 22.4 & 24.5 & 25.1 & 27.4 & 34.1 & 32.2 & 39.6 & 37.4 & \textbf{17.8} & 18.9 & 22.4 & 23.7 & 22.8 & 24.0 & 25.5 & 26.8 & 26.2 & 27.0 & 28.2 & 29.0 \\
\textsc{DOVE-API} & \textbf{32.8} & \textbf{31.8} & \textbf{43.4} & \textbf{42.1} & \textbf{40.4} & 37.8 & \textbf{52.7} & \textbf{49.3} & 16.6 & \textbf{20.9} & 25.5 & \textbf{32.0} & \textbf{28.5} & \textbf{29.8} & \textbf{37.8} & \textbf{39.5} & \textbf{31.1} & \textbf{30.9} & \textbf{41.1} & 40.8 \\
\bottomrule
\end{tabular}
\par
\begin{minipage}{\linewidth}
\small
\raggedright
T and M denote runtime and peak traced Python memory, respectively; all values are percentages.\par
\textit{LLM abbreviations:}
Qwen3-Coder = Qwen3-Coder-480B-A35B;
Llama-4 = Llama-4-Scout-17B-16E;
DeepSeek-V3 = DeepSeek-Chat-V3-0324.
\end{minipage}
\endgroup
\caption{API-efficiency results across five backbone LLMs. The best result for each model and metric is shown in bold.}
\label{tab:evolution-main}
\end{table*}

\paragraph{Overall.}
Table~\ref{tab:efficiency-results} reports functional correctness and API-efficiency results under the evaluated workloads. 
The correctness rate ranges from $46.9\%$ to $76.6\%$ across models. When considering all benchmark tasks, the proportion of implementations that are both functionally correct and significantly more efficient than the human-written references ranges from $5.7\%$ to $15.5\%$ for runtime and from $8.4\%$ to $16.6\%$ for memory.
Conditioned on functional correctness, these rates increase to $10.7\%$--$20.4\%$ for runtime and $17.9\%$--$21.7\%$ for memory.

\textbf{\textit{Correctness and API efficiency are distinct capabilities}.}
A high correctness rate does not necessarily translate into efficient API usage. 
For example, Gemini-3-Flash achieves the highest correctness rate ($76.6\%$), but only $20.2\%$ of its correct implementations achieve significant runtime improvements and $21.7\%$ achieve memory improvements.
Conversely, models with lower correctness rates may still identify efficient API alternatives on a comparable fraction of correct generations. These results indicate that producing functionally valid code and selecting efficient APIs represent different capabilities of LLMs.

\textbf{\textit{API-selection inefficiency persists across model families and scales}.}
The efficiency limitation appears across proprietary, open-weight, and code-specialized models. Increasing model size does not consistently improve API efficiency: within the Qwen2.5-Coder family, the 32B model does not outperform the 14B model in either runtime or memory efficiency, while general-purpose models such as GPT-5.2 and Gemini-3-Flash achieve comparable or better results than several code-specialized models. These findings suggest that model scale and code-oriented training alone are insufficient to ensure effective API selection.

\textbf{\textit{Memory optimization is more accessible than runtime optimization}.}
Across all evaluated models, conditional memory-efficiency rates exceed runtime-efficiency rates by $1.1$--$8.8$ percentage points. This model-dependent gap suggests that LLMs more readily identify memory-efficient API choices, whereas runtime optimization requires deeper understanding of API behavior and execution characteristics.

\section{\textsc{DOVE-API}}
\label{sec:method}

Overall, \textsc{EffiAPI} reveals that functional correctness alone does not ensure efficient API selection in LLM-generated code, motivating the method that can learn from execution-grounded optimization experience. 
To address this challenge, we propose \textsc{DOVE-API}, an online framework that couples task-level execution verification with skill-level replay verification for API-efficiency optimization.
As shown in Figure~\ref{fig:benchmark}, \textsc{DOVE-API} comprises three stages: \emph{execution-verified candidate exploration}, \emph{trace-based experience distillation}, and \emph{replay-verified skill updating}.
Together, these stages form a dual-level verification process: execution feedback determines which API implementations are effective, while replay validation determines which accumulated optimization knowledge can be safely transferred to future tasks.

\subsection{Execution-Guided Candidate Exploration}

For each task $\tau_i$, let $a_i^0$ denote the initial %functionally correct 
implementation to be optimized. Given the deployed skill $\Phi_v$ and executable template $H_i$, a fixed-parameter LLM generates up to five alternative API implementations,
$\{a_i^j\}_{j=1}^{K_i}$, where $K_i\leq5$. This budget allows multiple alternatives to be explored while bounding execution cost.

The baseline $a_i^0$ and all candidates are instantiated in the same template $H_i$ and evaluated over five runs. Each run verifies functional correctness and records runtime and peak memory. A candidate is discarded if any run raises an exception, times out, terminates abnormally, or fails the task-specific validator. For the remaining candidates, $T_i(\cdot)$ and $M_i(\cdot)$ denote median runtime and median peak traced Python memory across the five runs, respectively.

We measure runtime speedup and peak-memory ratio relative to the baseline as
\begingroup
\small
\begin{equation}
S_i^T(a_i^j)
=
\frac{T_i(a_i^0)}{T_i(a_i^j)},
\qquad
R_i^M(a_i^j)
=
\frac{M_i(a_i^j)}{M_i(a_i^0)}.
\end{equation}
\endgroup
Thus, $S_i^T>1$ indicates runtime acceleration, whereas $R_i^M<1$ indicates reduced memory usage. We define candidate utility as
\begingroup
\small
\begin{equation}
J_i(a_i^j)
=
\log S_i^T(a_i^j)
+
\lambda_M\bigl(1-R_i^M(a_i^j)\bigr),
\end{equation}
\endgroup
treating runtime as the primary objective and memory efficiency as a secondary objective, where $\lambda_M = 0.2$.

% A candidate is admissible only if it passes correctness validation, achieves at least a $2\%$ runtime speedup, $\bigl(S_i^T(a_i^j)\geq1.02\bigr)$, and, when memory measurements are available, increases peak memory by no more than $10\%$, $\bigl(R_i^M(a_i^j)\leq1.10\bigr)$. 
% We select the admissible candidate with the highest utility 

A candidate is admissible only if it passes all correctness
checks, achieves at least a 2\% runtime speedup,$\bigl(S_i^T(a_i^j)\geq1.02\bigr)$ and, when
memory is available, increases peak memory by no more
than $10\%$, $\bigl(R_i^M(a_i^j)\leq1.10\bigr)$. Let $\mathcal{E}_i(\Phi_v)$ denote the resulting admissible set.
For each task $\tau_i$, the selected implementation under skill $\Phi_v$ is
\[
a_i^{\mathrm{sel}}(\Phi_v)=\arg\max_{a\in E_i(\Phi_v)} J_i(a).
\]
If no candidate qualifies, the baseline $a_i^0$ is retained.

\subsection{Trace-Based Experience Distillation}

After processing task $\tau_i$, \textsc{DOVE-API} records an optimization trace
\begingroup
\small
\begin{equation}
z_i=
\left(
v_i,
\kappa_i,
a_i^0,
a_i^{\mathrm{sel}},
o_i,
\mathcal{C}_i
\right),
\qquad
\mathcal{C}_i=\{c_i^j\}_{j=1}^{K_i},
\end{equation}
\endgroup
where $v_i$ denotes the deployed skill version, $\kappa_i$ summarizes the task and its workload characteristics, $a_i^{\mathrm{sel}}$ is the selected implementation, and $o_i\in\{0,1\}$ indicates whether an admissible candidate replaces the baseline. If no candidate qualifies, $o_i=0$ and $a_i^{\mathrm{sel}}=a_i^0$.

Each candidate record $c_i^j$ stores the candidate implementation, correctness outcome, runtime, peak memory, speedup, memory ratio, utility, admissibility decision, and rejection reason. The trace therefore preserves both validated improvements and unsuccessful attempts, together with the task conditions under which they occur. %Importantly, the outcome of $\tau_i$ is recorded before $z_i$ enters the experience buffer, so its information can influence only subsequent tasks.
Importantly, every optimization trace $z_i$ is added to the experience buffer only after the optimization of $\tau_i$ is complete; it can therefore affect only future skill updates and subsequent tasks.

\paragraph{Trace Organization.}
After every 20 tasks, the framework collects up to 50 recent traces into $\mathcal{Z}_v$. A deterministic organizer compresses them into $d_v=\operatorname{Organize}(\mathcal{Z}_v)$, which summarizes successful transformations, searches without admissible improvements, and regressive or incorrect candidates, together with their workload-dependent applicability conditions.
The framework additionally maintains a rejection memory $\mathcal{R}_v$ containing up to 10 recently rejected skill updates. Each record stores the proposed edits, aggregate replay outcomes for the deployed and candidate skills, and the corresponding rejection reason.

\paragraph{Skill Edit Generation.}
The skill-editing LLM receives $(\Phi_v,d_v,\mathcal{R}_v)$ and proposes up to three transferable edits, including rule addition, refinement, or removal. Edits may encode only reusable API-optimization knowledge and must exclude task-specific answers, identifiers, and constants.
Validated edits are applied sequentially to produce a candidate skill $\widehat{\Phi}_{v+1}$. Duplicate additions are ignored, whereas refinement and deletion require an exact target match. We cap the candidate skill at $12{,}000$ characters to control prompt growth. The candidate is not deployed until it passes replay verification.

\subsection{Replay-Verified Skill Evolution}

At evolution round $v$, the 30 most recently processed tasks form the replay set $\mathcal{B}_v$; if fewer than 30 tasks are available, all previously processed tasks are used.

\paragraph{Paired Replay Evaluation.}
The deployed skill $\Phi_v$ and candidate skill $\widehat{\Phi}_{v+1}$ are evaluated independently on the same replay set. For each skill and task, the framework repeats the complete candidate-exploration procedure under identical templates and execution conditions. Replay therefore compares the executable outcomes induced by the two skills rather than their textual content.

For a skill $\Phi$, let
$\mathcal{A}_v(\Phi)\subseteq\mathcal{B}_v$
denote the replay tasks for which the exploration procedure selects an
admissible improvement. Replay evaluates $\Phi$ using four aggregate metrics.
The optimization rate is defined as
\begingroup
\small
\begin{equation}
\mathcal{A}_v(\Phi)
=
\{\tau_i\in\mathcal{B}_v:o_i(\Phi)=1\},
\qquad
R_{\mathrm{opt}}^v(\Phi)
=
\frac{|\mathcal{A}_v(\Phi)|}{|\mathcal{B}_v|}.
\end{equation}
\endgroup
The mean valid speedup $\overline{S}_v^T(\Phi)$ is the average runtime
speedup over tasks in $\mathcal{A}_v(\Phi)$ and is set to $1$ when no
admissible improvement is found. The correctness rate
$R_{\mathrm{cor}}^v(\Phi)$ is the proportion of replay tasks whose final
implementations pass all correctness checks, whereas the regression rate
$R_{\mathrm{reg}}^v(\Phi)$ is the proportion whose final runtime exceeds
that of the corresponding baseline. We aggregate these metrics into the
replay score
\begingroup
\small
\begin{equation}
\begin{aligned}
Q_v(\Phi)
={}&R_{\mathrm{opt}}^v(\Phi)
+0.5\max\{0,\overline{S}_v^T(\Phi)-1\}\\
&+0.3R_{\mathrm{cor}}^v(\Phi)
-R_{\mathrm{reg}}^v(\Phi).
\end{aligned}
\end{equation}
\endgroup
The fixed weights prioritize optimization coverage, assign secondary rewards to speedup magnitude and functional correctness, and penalize runtime regression;
all replay metrics are computed from implementations selected by the task-level utility $J_i$.

\paragraph{Skill Update Decision.}
The candidate skill is deployed only if it improves the replay score by more than $0.001$ and keeps the regression rate at or below $0.25$:
\begingroup
\small
\begin{equation}
\Phi_{v+1}
=
\begin{cases}
\widehat{\Phi}_{v+1},
&
\begin{aligned}
&Q_v(\widehat{\Phi}_{v+1})
>
Q_v(\Phi_v)+0.001,\\[-1mm]
&R^v_{\mathrm{reg}}(\widehat{\Phi}_{v+1}) \le 0.25,
\end{aligned}
\\
\Phi_v,
& \text{otherwise}.
\end{cases}
\end{equation}
\endgroup
These gates require aggregate improvement while bounding cross-task regression. Rejected updates are not deployed; their edits, replay outcomes, and rejection reasons are retained in $\mathcal{R}_v$ as negative experience for future evolution.

\section{Evaluation}
\label{sec:evaluation}

\paragraph{Experimental Setup.}
We evaluate five representative LLMs: Qwen3-Coder-480B-A35B, Gemini-3-Flash, Llama-4-Scout-17B-16E, DeepSeek-Chat-V3-0324, and GPT-5.2. 
Since no existing method directly targets API-level efficiency optimization, we compare \textsc{DOVE-API} with six baselines across three categories: general generation and refinement (\textbf{Direct Generation}, \textbf{Multi-Prompt}~\cite{cheng2026empiricalstudyeffectsprompts}, \textbf{CoT}~\cite{wei2022chain}, and \textbf{Self-Refine}~\cite{madaan2023selfrefine}); 
the code-efficiency optimization method \textbf{Effi-Learner}~\cite{EffiLearner}; 
and the general-purpose skill-based method \textbf{SkillPro}~\cite{skillpro}.
For \textsc{DOVE-API}, each model generates candidate implementations and skill edits from an initially empty skill document. We follow the empirical-study protocol and report $\mathrm{OverallEff}$ and $\mathrm{CondEff}$; baseline details are provided in Appendix~\ref{app:baselines}.

\paragraph{Overall Results.}
Table~\ref{tab:evolution-main} shows that \textsc{DOVE-API} achieves the best result in 16 of 20 model--metric combinations and the highest five-model macro-average on all four metrics. Compared with the six baselines, its macro-averaged runtime and memory $\mathrm{OverallEff}$ improve by $17.4\%$--$205.5\%$ and $14.7\%$--$189.0\%$, respectively.
The corresponding $\mathrm{CondEff}$ gains are $12.3\%$--$112.4\%$ and $10.0\%$--$102.5\%$.
The gains are largest over prompt-only baselines and remain positive in macro-average over stronger iterative and skill-based baselines, indicating broad cross-model improvements.

% \subsection{Ablation Study}
% \label{sec:Ablation Study}

\begin{table}[!t]
\centering
% \vspace{-0.2cm}
\small
\setlength{\tabcolsep}{4pt}
\begin{tabular}{@{}lcccc@{}}
\toprule
Configuration
& \multicolumn{2}{c}{OverallEff}
& \multicolumn{2}{c}{CondEff} \\
\cmidrule(lr){2-3}
\cmidrule(lr){4-5}
& \shortstack{Time\\(\%)}
& \shortstack{Memory\\(\%)}
& \shortstack{Time\\(\%)}
& \shortstack{Memory\\(\%)} \\
\midrule

% \multicolumn{5}{l}{\textit{Component Ablation}} \\
w/o Skill
& 37.4 & 36.8 & 48.8 & 48.0 \\
One Candidate
& 31.7 & 29.7 & 41.4 & 38.8 \\

\midrule
% \multicolumn{5}{l}{\textit{Hyperparameter Sensitivity}} \\
$\lambda_M=0.05$
& 36.4 & 35.0 & 47.5 & 45.7 \\
$\lambda_M=0.4$
& 37.5 & 36.7 & 49.0 & 47.9 \\
$\lambda_M=0.2$ (\textsc{DOVE-API})
& \textbf{40.4}
& \textbf{37.8}
& \textbf{52.7}
& \textbf{49.3} \\

\bottomrule
\end{tabular}
\normalsize
\caption{Component ablation and hyperparameter sensitivity on Gemini-3-Flash.}
\label{tab:evolution-ablation}
\end{table}

\paragraph{Ablation Study.}
Table~\ref{tab:evolution-ablation} shows that both cross-task skill accumulation and multi-candidate exploration are important to \textsc{DOVE-API}. Removing the evolving skill decreases runtime and memory $\mathrm{OverallEff}$ by 3.0 and 1.0 percentage points, respectively, and reduces the corresponding $\mathrm{CondEff}$ by 3.9 and 1.3 points. Restricting exploration to a single candidate causes larger drops of 8.7 and 8.1 points in $\mathrm{OverallEff}$ and 11.3 and 10.5 points in $\mathrm{CondEff}$. These results suggest that accumulated experience provides transferable optimization guidance, while multiple candidates are needed to sufficiently explore task-specific alternatives.

\paragraph{Hyperparameter Sensitivity Study.}
We further study the memory coefficient $\lambda_M$ in the candidate utility function (as shown in Table~\ref{tab:evolution-ablation}). The default setting, $\lambda_M=0.2$, achieves the best result across all four metrics. Changing it to $0.05$ or $0.4$ leads to moderate performance degradation, with the smaller value causing a larger drop. This indicates that \textsc{DOVE-API} is reasonably robust to $\lambda_M$, while $0.2$ provides the best balance between runtime improvement and memory control.

\section{Conclusion}
\label{sec:conclusion}

This work investigates API selection as a distinct source of inefficiency in LLM-generated code. We introduce \textsc{EffiAPI}, an executable benchmark of 2,436 tasks that isolates API-level choices under fixed, task-specific workloads. Experiments on 17 LLMs reveal that functional correctness does not guarantee efficient API usage. We further propose \textsc{DOVE-API}, which combines execution-verified exploration, experience distillation, and replay-verified skill evolution. Across five backbone LLMs, \textsc{DOVE-API} consistently improves runtime and memory efficiency while maintaining comparable functional correctness.

\ifincludeacknowledgments
\section*{Acknowledgments}
\AcknowledgmentsText
\fi

\bibliography{aaai2027}

\clearpage
\appendix

\section{Appendix Overview}
\label{app:overview}

This appendix provides additional details about the construction and analysis
of \textsc{EffiAPI}, the implementation and evaluation of \textsc{DOVE-API},
and the experimental procedures used in the main paper.

Section~\ref{app:benchmark} expands the benchmark construction protocol, and
Section~\ref{app:prompts} documents the model-facing inputs.  We then provide
additional empirical-study details in Section~\ref{app:empirical-details},
followed by the implementation of \textsc{DOVE-API} in
Section~\ref{app:dove-details}.  Sections~\ref{app:baselines}--\ref{app:qualitative-analysis} describe the baselines, additional quantitative
results, and qualitative cases.  Section~\ref{app:reproducibility} concludes
with artifact, validity, and ethical considerations.

\section{Additional Details of \textsc{EffiAPI}}
\label{app:benchmark}

This section supplements Section~3 of the main paper with the complete
benchmark construction and quality-control protocol.

\subsection{Stack Overflow Data Collection and Candidate Mining}
\label{app:data-collection}

We restored a 2024 Stack Overflow relational database mirror distributed as an
approximately 31~GB compressed torrent archive.  The restored database occupied
approximately 202~GB and contained 59,819,048 posts.  We scanned answer records
in the \texttt{Posts} table (\texttt{PostTypeId = 2} with a nonzero parent
question identifier) in batches of one million post identifiers.

For each answer, we parsed every preformatted code block and searched for paired
code and timing observations.  The extractor handles direct
\texttt{timeit(...)} calls, IPython \texttt{\%timeit} commands, notebook input
and output prompts, shell-style invocations, inline timing comments, and the
standard ``per loop'' output formats.  Reported times in minutes, seconds,
milliseconds, microseconds, and nanoseconds are normalized to milliseconds.
Continuation lines are joined to their preceding expression, whereas unrelated
lines separate adjacent timing groups.

Within each continuous group, all distinct implementations with aligned timing
observations are paired.  The implementation reported as faster in the source
discussion is stored first, followed by its slower alternative and the two
source timings.  Records with missing timings or identical implementations are
removed, and exact duplicates are discarded within each extraction batch.  The
post identifiers are used to recover the corresponding question and discussion
context for subsequent construction.  This procedure produced 29,552 candidate
instances.

\subsection{Executable Template Construction}
\label{app:template-construction}

For each mined instance, Qwen3-235B-A22B receives the associated discussion and
the faster human-written implementation.  The model constructs a self-contained
Python task with a concise problem statement, all required imports, a
task-specific workload, an expected result expression, and a correctness
validator.  When the source discussion states performance-relevant input
properties, including data type, size, shape, sparsity, or distribution, the
construction preserves them in the workload.

Every stored record contains a source question identifier, a task identifier,
the source question description, a concise generated task description, the
human-written implementation, the expected result expression, and the
executable template.  The template contains exactly one occurrence of each of
\texttt{<QUESTION\_FILL>}, \texttt{<ANSWER\_FILL>}, and
\texttt{<EXPECTED\_FILL>}.  The first marker receives the task description, the
second isolates the implementation to be generated, and the third receives the
stored expected result only during execution.

The final templates use \texttt{time.perf\_counter()} for runtime and
\texttt{tracemalloc} for peak traced Python memory.  We use
\texttt{tracemalloc} because it is part of the Python runtime, can be started
and reset inside the measured region, and reports a consistent peak-allocation
quantity for the same process and template across implementations.  It also
avoids conflating allocator state from previous tasks with the measured answer
computation.  This quantity intentionally measures Python-level traced memory;
allocations performed internally by native C/C++ extensions are not fully
visible, so the memory result is interpreted as peak traced Python memory
rather than total resident memory.  Workload construction is placed before the
measured region, and correctness validation follows it.  All
2,436 released templates satisfy the three-marker contract and parse after
placeholder materialization.  During model generation, the expected-result
marker remains empty; neither the stored expected result nor the human-written
reference is exposed to the code-generation or skill-editing LLM.

\subsection{Validation and API-Focused Filtering}
\label{app:benchmark-filtering}

We first instantiate each generated template with its human-written
implementation and expected result.  An instance is retained only if the
materialized program parses, terminates normally, and passes its task-specific
validator.  This execution stage retains 5,019 instances.

We then remove tasks whose performance difference is not primarily attributable
to localized API selection.  This stage combines static API-call analysis,
LLM-assisted semantic assessment, and manual verification.  The static check
identifies the calls used by the paired implementations; semantic assessment
examines whether their difference represents an API-level alternative under the
fixed context; manual verification provides final quality control over the task,
workload, validator, and attribution.  After this filtering, 2,436 tasks remain
in \textsc{EffiAPI}.

The filtering decision requires that the two answer slots call identifiable
APIs, that the surrounding algorithm, inputs, and validator remain fixed, and
that the difference represent a localized API alternative.  Instances that
fail any of these checks are excluded.

\subsection{Benchmark Composition and Statistics}
\label{app:benchmark-statistics}

The final artifact contains 2,436 unique task identifiers associated with 2,436
unique source-question identifiers.  Table~\ref{tab:benchmark-dependencies}
reports the most frequent third-party dependencies identified by parsing each
executable template.  Since one task may import multiple libraries, the rows are
not mutually exclusive.  NumPy and Pandas dominate the benchmark, but the
templates also cover scientific-computing and specialized data-processing APIs.

The benchmark is intentionally task-balanced rather than library-balanced:
each task contributes one fixed executable context and one localized answer
slot.  Dependency coverage therefore describes the source-derived workload and
is not used as a weighting factor in the model comparisons.  Results should be
read as within-template API comparisons; they are not estimates of the
frequency of API use in general Python software.

\begin{table}[t]
\centering
\begin{tabular}{@{}lrr@{}}
\toprule
Dependency & Tasks & Coverage (\%) \\
\midrule
NumPy & 1,860 & 76.4 \\
Pandas & 1,088 & 44.7 \\
SciPy & 69 & 2.8 \\
NumExpr & 10 & 0.4 \\
Scikit-learn & 6 & 0.2 \\
\bottomrule
\end{tabular}
\caption{Frequent third-party dependencies in \textsc{EffiAPI}. Counts overlap
because a task may import more than one dependency.}
\label{tab:benchmark-dependencies}
\end{table}

\subsection{Correctness Validators and Workload Fidelity}
\label{app:validators}

Correctness is checked inside each executable template rather than by a single
benchmark-wide equality rule.  Validators therefore reflect the output type and
semantics of the task.  Across the final templates, 475 tasks use
\texttt{numpy.array\_equal}, 289 use \texttt{numpy.allclose}, and 536 use an
object-specific \texttt{equals} method; these counts are not mutually exclusive.
The remaining tasks use task-specific scalar, container, structural, or logical
comparisons.  This design permits numerical tolerance where appropriate while
retaining exact checks for discrete outputs.

The workload is fixed before candidate generation, so all candidate and
reference implementations for a task receive the same input objects and
surrounding control flow.  Only the designated answer slot changes.  This
restriction prevents algorithm and workload changes from being conflated with
the localized API choice under study.

\section{Prompts and Input Formats}
\label{app:prompts}

This section documents all model-facing inputs required to reproduce the
benchmark and optimization experiments.

\subsection{Benchmark Construction Prompt}
\label{app:benchmark-prompt}

The construction interface exposes a problem summary and a private
reference expression to the template-construction model.  The reference is
used only to infer intended behavior, output type, and workload; it must not be
reproduced in the generated program.  The generated source is required to be
self-contained and deterministic, to include exactly one occurrence of each
placeholder, and to measure only the answer computation.  It must assign the
answer and expected result to their respective markers, perform a type-aware
correctness check, and print correctness, runtime, and current/peak memory in a
fixed order.

The validator rejects responses with missing or duplicated markers,
missing measurement or output fragments, leaked reference expressions, or
syntax errors after placeholder substitution.  Source text is sanitized before
model use: HTML is removed and recognized credentials, e-mail addresses, URLs,
and user-specific paths are replaced with neutral placeholders.  The contract
above defines the reproducible interface.

\subsection{Code Generation Prompt}
\label{app:generation-prompt}

The input contract is a JSONL stream.  A template record contains the fields
\texttt{id}, \texttt{question}, \texttt{expected}, and \texttt{question\_model};
the model-answer stream contains the same \texttt{id} and an
\texttt{LLM\_answer}.  Records are joined by the string representation of the
identifier, and incomplete joins are rejected.

For direct generation, the model receives the task description and a template
in which only \texttt{<ANSWER\_FILL>} is exposed; \texttt{<QUESTION\_FILL>} is
filled with the task text and \texttt{<EXPECTED\_FILL>} remains empty.  The
requested output is the localized expression or short statement sequence that
belongs in \texttt{<ANSWER\_FILL>}, not a rewritten full program.  This format
preserves the fixed imports, inputs, validator, and measurement code.

\subsection{Candidate Exploration Prompt}
\label{app:exploration-prompt}

The candidate-generation prompt presents four fields: the current natural-
language performance skill, the task description, the executable template with
\texttt{<QUESTION\_FILL>} filled and \texttt{<ANSWER\_FILL>} and
\texttt{<EXPECTED\_FILL>} empty, and the existing model answer used as the
baseline.  The model is asked for up to five
JSON records, each containing an \texttt{answer} and a brief \texttt{reason}.
Candidates must replace only the answer slot, preserve correctness and output
type, and prefer API-level runtime or memory improvements.  The prompt also
asks the model to include the original answer as a safe candidate when it may
already be optimal.

The system contract uses the explicit placeholder names
\texttt{<QUESTION\_FILL>}, \texttt{<ANSWER\_FILL>}, and
\texttt{<EXPECTED\_FILL>}; it forbids changes to imports, inputs, expected results,
timing code, memory instrumentation, and print statements.  Invalid or
non-JSON responses are repaired or retried by the candidate-generation client;
candidates that
remain unusable are discarded before execution.

\subsection{Skill Editing Prompt and Edit Schema}
\label{app:skill-editing-prompt}

The skill-editing prompt asks for bounded edits to a reusable natural-language
performance skill rather than direct optimization of one sample.  It provides
the current skill, an organized summary of recent optimization traces, and the
recent rejection memory.  Proposed rules must be general API-level knowledge,
include applicability conditions when needed, preserve correctness as the
highest priority, avoid sample-specific constants and identifiers, and mention
risky or rejected patterns when useful.

Each edit is a JSON object with an operation, optional exact target, optional
content, and a reason.  The allowed operations are \texttt{append},
\texttt{replace}, and \texttt{delete}.  Malformed edits are skipped.  Duplicate
appends are ignored; replacement and deletion require an exact target match and
modify at most one occurrence.

\section{Additional Empirical-Study Details}
\label{app:empirical-details}

This section supplements the 17-model empirical study in Section~4 of the main
paper.

\subsection{Models and Generation Configuration}
\label{app:model-configurations}

The empirical study evaluates the 17 models listed in the main paper, spanning
proprietary, open-weight, general-purpose, and code-specialized systems.  The
optimization evaluation uses five backbones:
Qwen3-Coder-480B-A35B, Gemini-3-Flash, Llama-4-Scout-17B-16E, DeepSeek-Chat-
V3-0324, and GPT-5.2.  Each backbone uses the same answer-slot interface and
the same task-specific generation contract described above.

The online candidate generator requests JSON containing up to five answer-slot
expressions and a short reason for each.  The original answer is inserted as a
safety candidate when the model does not return it.  Duplicate normalized
answers are evaluated once, and malformed candidate records are discarded
before execution.

\subsection{Execution Environment and Dependencies}
\label{app:execution-environment}

The evaluation environment uses a modern Python implementation and fixed
dependency versions.  The reported-paper protocol uses isolated child
processes and temporary working directories, pins workers to dedicated logical
CPUs, restricts numerical libraries to one thread, and applies a 120-second
per-run timeout.
The evaluation machine has one Intel
Core i7-14700K socket (20 physical cores and 28 logical CPUs), approximately
62~GiB of RAM, and one NVIDIA GeForce RTX 4090 with 24~GiB of device memory.
It runs an Ubuntu 24.04.1-based Linux system (kernel 7.0.0-28-generic) with
CPython 3.12.7.  The GPU is
not used by the independent CPU measurements; model-service inference is
performed by the configured model provider.  These identifiers make the
environment self-checkable without exposing a host name or account.

\subsection{Measurement and Statistical Procedures}
\label{app:statistical-procedures}

The generated implementation and its human-written reference are instantiated
in the same executable template and evaluated with identical inputs,
repetition counts, and instrumentation.  Each measured execution has a
120-second timeout; when warm-up is enabled, the enclosing child-process
budget accommodates both the discarded warm-up and the measured execution.
Every run is executed in a fresh process.  Evaluation workers are pinned to dedicated
logical CPUs, and numerical libraries are restricted to one thread.  Runtime
is measured with a high-resolution monotonic timer, while peak traced Python
memory is measured with \texttt{tracemalloc}.  This instrument is selected for
its process-local, repeatable Python-allocation trace and its ability to delimit
the answer computation; it does not attempt to measure every native allocation
made below Python.  Workload construction and output validation are outside the
measured region.

We use the manuscript's notation throughout this subsection and the following
audit definitions: $\mathcal{D}$ is the complete benchmark, $\mathcal{C}_m$
is model $m$'s functionally correct task set, $\mathcal{E}_m^d$ is the
metric-eligible subset, $X_i^{\mathrm{LLM},d}$ and
$X_i^{\mathrm{ref},d}$ are the filtered measurement vectors, $q_i^d$ is the
Benjamini--Hochberg-adjusted $p$-value, and $\Delta_i^d$ is the relative
median reduction.  Later audit-only quantities are explicitly marked as such.

The functional-correctness rate used in the main paper is
\begin{equation}
 \mathrm{Correct}_m
 =\frac{|\mathcal{C}_m|}{|\mathcal{D}|}\times100\% .
\end{equation}

The two implementations are compared as a paired sequence rather than as two
uncontrolled batches.  In odd-numbered rounds the reference is executed first
and in even-numbered rounds the generated implementation is executed first;
thus each ordering occurs 15 times in the 30-round protocol.  Before each
recorded execution, the same program is run once as a warm-up and its output is
discarded.  The recorded execution then starts with a new global namespace and
a new temporary working directory.  This removes variables and temporary files
left by warm-up while retaining the intended warm state of imported libraries
and runtime kernels.  Timing and memory have separate round streams, so a
missing or interrupted round in one stream does not create a duplicated
measurement in the other.

Each child process and all of its descendants are monitored.  The evaluator
stops a measured execution at its timeout or when the unique memory use of the process
tree exceeds the 8~GiB cap.  New work is delayed when host memory is already
above approximately 82\%, and active work is terminated near 95\% to prevent
one task from affecting subsequent tasks.  These limits are reproducibility and
resource controls; they are not intended as a security sandbox.  CPU affinity
and explicit limits on BLAS/OpenMP-style thread pools prevent an implementation
from silently changing the amount of parallel hardware used by a measurement.

The child emits a small machine-readable record containing a correctness flag,
elapsed time, and (for memory rounds) current and peak traced allocation.  The
analysis accepts a value only when it is finite and non-negative and when the
required record is present.  A correctness pass is identified by the expected
result validator; exceptions, timeouts, malformed output, and failed
validation are therefore not counted as correct answers.  Correctness is
computed before efficiency eligibility, so a task can be correct but be
excluded from a particular efficiency test if too few valid repetitions remain.
For transparency, the serialized fields correspond to a ``yes''/``no'' result,
a time value, and memory values in kilobytes; the parser uses the final valid
time value in a record and the reported peak value for memory.

For every task, we collect 30 measurements from each implementation in paired
rounds.  Runtime and memory measurements are processed independently.  Invalid
measurements and upper-tail outliers with a modified median absolute deviation
(MAD) score above 3.5 are removed.  Specifically, for a vector $x$, define
the median, MAD, and retained indicator as
\begin{equation}
\begin{aligned}
 \widetilde{x}&=\operatorname{median}(x),\qquad
 \operatorname{MAD}(x)=\operatorname{median}_j
       |x_j-\widetilde{x}|,\\[-1mm]
 I_j&=\mathbf{1}\!\left[0.6745\,\frac{x_j-\widetilde{x}}
 {\operatorname{MAD}(x)}\leq 3.5\right]
 \quad\text{when }\operatorname{MAD}(x)>0.
\end{aligned}
\end{equation}
Here $x_j$ is the $j$th measurement and $\widetilde{x}$ is the sample
median.  The subscript $j$ in $\operatorname{median}_j$ means that the median
is taken over all measurement indices.  The constant $0.6745$ is the standard
MAD-to-standard-deviation scaling factor used in the modified z-score.  The
number $3.5$ is the upper-tail cutoff.  The notation
$\mathbf{1}[\mathord{\cdot}]$ is an indicator: it equals one when the
condition inside the brackets holds and zero otherwise, so $I_j=1$ retains
the measurement and $I_j=0$ removes it.  The square brackets are grouping
delimiters for this condition, not an additional operation.  The command
$\qquad$ in the first line is only a typesetting space between the definitions
of the median and MAD and has no mathematical meaning; likewise,
$\quad\text{when }\operatorname{MAD}(x)>0$ states the condition under which
the displayed ratio is defined.
Only the upper tail is removed.  When the MAD is zero and the median is
positive, the fallback rule retains $x_j\leq10\widetilde{x}$; when both are
zero, no value is removed by this rule.  The reference and generated vectors
are filtered separately and a paired observation is retained only if both
values pass their respective masks.  A task is eligible for a metric only when
both implementations retain at least 20 valid measurements.

For each eligible task, we use a two-sided Mann--Whitney $U$ test
to compare the generated and reference measurement distributions.  The
resulting $p$-values are adjusted with the Benjamini--Hochberg procedure
separately for every model and metric.  A generated implementation is classified
as significantly more
efficient only when the adjusted $p$-value is below 0.05 and its median runtime
or peak memory is lower than that of the reference.  The
\textsc{OverallEff} and \textsc{CondEff} metrics then use all benchmark tasks
and functionally correct tasks as their respective denominators, as defined in
the main paper.

\subsection{Evaluation Implementation}
\label{app:evaluation-implementation}

The evaluator first constructs a task-indexed join of four records: the timing
template, the memory template, the human-written reference answer, and one
generated answer.  A generated record is usable only when its identifier and
answer field are present; unmatched records are not silently paired with a
different task.  The joined records are rendered with the same task text and
expected-result validator, and the reference and generated expressions are
then executed under the common conditions described above.  Timing-round and
memory-round outputs are retained independently, including the round number,
task identifier, correctness result, and parsed measurements.

The 30 paired rounds execute both implementations consecutively on the same
worker and CPU placement, with the first implementation alternating by round.
Each completed round is committed independently.  Consequently, an
interrupted evaluation can continue from the last completed round without
reusing an old measurement or changing the ordering of already recorded
rounds.  A run-level checkpoint is used only to identify completed work; it
does not alter the measured values.

For analysis, the timing round with the largest number of correct generated task
identifiers is selected.  Ties are broken by the number of tasks having a
finite reference--generated timing pair, and then by the earlier round number.
The selected round's correct-identifier set defines the correctness-conditioned
task set.  All available timing rounds and all available memory rounds are
then searched for measurements of exactly this set, so round selection does
not preferentially select a memory result.  A task contributes to a metric
only after parsing, finite/non-negative checks, upper-tail filtering, and the
minimum-sample rule have all succeeded.

For each model and metric, the analysis computes the correctness rate, the
median measurements and relative reductions for eligible tasks, and the
two-sided Mann--Whitney $U$ tests with Benjamini--Hochberg correction described
above.  These task-level quantities are aggregated into the
\textsc{OverallEff} and \textsc{CondEff} measures used in the main paper.

\subsection{Additional API-Efficiency Results}
\label{app:additional-empirical-results}

The main-paper table reports the complete model--method comparison for the
optimization study.  The percentages are computed from the paired 30-round
measurements using the protocol in Section~\ref{app:statistical-procedures};
measurements are grouped by model, method, metric, and task set.
For the five-backbone optimization study, the reported macro-average gives
each backbone equal weight:
\begin{equation}
 \overline{E}^{\,\mathrm{macro}}
 =\frac{1}{5}\sum_{b=1}^{5}E_b,
 \qquad E_b\in\{\mathrm{OverallEff}_b^d,\mathrm{CondEff}_b^d\}.
\end{equation}
Here $E_b$ is first computed from task-level outcomes for backbone $b$.
A pooled micro-average would instead sum the corresponding efficient-task
counts and denominators before taking their ratio; it is not the aggregation
reported for the optimization table.

\subsection{Regression Definitions and Auditability}
\label{app:regression-audit}

For a correct model--task pair, let $X_i^{\mathrm{LLM},d}$ and
$X_i^{\mathrm{ref},d}$ denote the filtered measurements for metric
$d\in\{T,M\}$.  The relative overhead is an audit-only reparameterization of
the manuscript's reduction, not a replacement for it:
\begin{equation}
\begin{aligned}
 O_i^d
 &=\frac{\operatorname{median}(X_i^{\mathrm{LLM},d})}
          {\operatorname{median}(X_i^{\mathrm{ref},d})},\\[-1mm]
 \Delta_i^d&=1-O_i^d .
\end{aligned}
\end{equation}
Thus $O_i^d>1$ means that the generated implementation has a larger median
measurement, whereas a statistically significant regression additionally
requires the adjusted two-sided test to satisfy $q_i^d<0.05$.  Equivalently,
for a positive reference median, the main-paper reduction is exactly
\begin{equation}
 \Delta_i^d
 =\frac{\operatorname{median}(X_i^{\mathrm{ref},d})
       -\operatorname{median}(X_i^{\mathrm{LLM},d})}
       {\operatorname{median}(X_i^{\mathrm{ref},d})}
 =1-O_i^d .
\end{equation}
Consequently, the main-paper efficient set is
\begin{equation}
 \mathcal{I}_m^d
 =\left\{i\in\mathcal{E}_m^d:\ q_i^d<0.05
   \land\Delta_i^d>0\right\}.
\end{equation}
The paper then reports
\begin{equation}
 \mathrm{OverallEff}_m^d=100\frac{|\mathcal{I}_m^d|}{|\mathcal{D}|},
 \qquad
 \mathrm{CondEff}_m^d=100\frac{|\mathcal{I}_m^d|}{|\mathcal{C}_m|},
\end{equation}
where $\mathcal{D}$ is the full benchmark and $\mathcal{C}_m$ is the set of
functionally correct tasks.  These are the definitions used in the main-paper
tables.  The per-model audit calculation additionally reports directional
fields.  Let $\mathcal{L}_m^d$ and $\mathcal{S}_m^d$ denote, respectively, the
tested tasks with significant larger and smaller candidate medians:
\begin{equation}
\begin{aligned}
 \mathcal{L}_m^d
 &=\bigl\{i:\ \text{task }i\text{ is tested},\ q_i^d<0.05,\\[-1mm]
 &\qquad \operatorname{median}(X_i^{\mathrm{LLM},d})
   >\operatorname{median}(X_i^{\mathrm{ref},d})\bigr\},\\
 \mathcal{S}_m^d
 &=\bigl\{i:\ \text{task }i\text{ is tested},\ q_i^d<0.05,\\[-1mm]
 &\qquad \operatorname{median}(X_i^{\mathrm{LLM},d})
   <\operatorname{median}(X_i^{\mathrm{ref},d})\bigr\}.
\end{aligned}
\end{equation}
For the per-model audit summary, the denominator
$|\mathcal{D}_m^{\mathrm{join}}|$ is the number of distinct task identifiers
observed across the available timing rounds for that model, before correctness
or metric-eligibility filtering.  Its directional percentage fields are
defined as
\begingroup
\small
\begin{equation}
 \mathrm{LargerPct}_m^d=100\frac{|\mathcal{L}_m^d|}
 {|\mathcal{D}_m^{\mathrm{join}}|},
 \quad
 \mathrm{SmallerPct}_m^d=100\frac{|\mathcal{S}_m^d|}
 {|\mathcal{D}_m^{\mathrm{join}}|}.
\end{equation}
\endgroup
Thus a task that is incorrect, lacks a valid pair, or is skipped for insufficient
measurements contributes to the denominator but not the numerator.  These
directional audit percentages differ from the conditional efficiency rate,
whose denominator is the number of functionally correct tasks, and from the
metric-eligibility set $\mathcal{E}_m^d$ used for task-level testing.
For completeness, the two-sided test is applied to the retained vectors, not
to their medians.  If $n$ tasks for a model have valid $p$-values for metric
$d$, order them as $p_{(1)}\leq\cdots\leq p_{(n)}$.  The adjusted value for
the task at rank $k$ is
\begin{equation}
 q_{(k)}=\min\!\left(1,\min_{\ell\geq k}\frac{n}{\ell}p_{(\ell)}\right).
\end{equation}
This Benjamini--Hochberg operation is performed separately for runtime and
memory; tasks skipped for insufficient samples do not enter the correction.
The rank-biserial effect reported in the summaries is computed from paired
differences $D_j=X_{i,j}^{\mathrm{LLM},d}-X_{i,j}^{\mathrm{ref},d}$.  After
discarding zero differences, let $W_+$ and $W_-$ be the sums of ranks of
$|D_j|$ for positive and negative differences.  Then
\begin{equation}
 r_{\mathrm{rb}}=\frac{W_+-W_-}{W_++W_-},
\end{equation}
with $r_{\mathrm{rb}}=0$ when all differences are zero.  This effect is
reported descriptively; significance is determined by the Mann--Whitney test
and its adjusted $q$-value.
For the ratio summaries, let $\mathcal{T}_m^d$ be the tested task set, and
let $\mathcal{L}_m^d$ and $\mathcal{S}_m^d$ be the larger and smaller
directional subsets above.  For positive finite ratios, the corresponding
geometric means are computed as
\begin{equation}
\begin{aligned}
 \mathrm{GMAll}_m^d
 &=\exp\!\left(\frac{1}{|\mathcal{P}_m^d|}
   \sum_{i\in\mathcal{P}_m^d}\log O_i^d\right),\\
 \mathrm{GMLarger}_m^d
 &=\exp\!\left(\frac{1}{|\mathcal{P}_{m,+}^d|}
   \sum_{i\in\mathcal{P}_{m,+}^d}\log O_i^d\right),
\end{aligned}
\end{equation}
where $\mathcal{P}_m^d=\{i\in\mathcal{T}_m^d:O_i^d>0\}$ and
$\mathcal{P}_{m,+}^d=\{i\in\mathcal{L}_m^d:O_i^d>0\}$; the analogous
$\mathrm{GMSmaller}_m^d$ replaces $\mathcal{L}_m^d$ with $\mathcal{S}_m^d$.
The audit summary also reports the median of the task-level ratios and the mean and
median rank-biserial effects.  These are geometric means of positive task-level
median ratios, not ratios of arithmetic means; the subset and denominator must
therefore accompany every reported number.  This distinction separates the
directional audit fields from the paper's efficiency rates in Table~1.

The headline 25.8\% runtime-regression rate, 29.2\% memory-regression rate,
and 3.94 and 2.21 overheads are the study-level values reported in the main
paper.  They should be read with the paper's correctness-conditioned
aggregation, whereas the per-model directional percentages above use
$|\mathcal{D}_m^{\mathrm{join}}|$.  The paper's \textsc{OverallEff} and
\textsc{CondEff} rates continue to use the explicit denominators in the
main-paper definitions and must not be replaced by the all-joined-task
denominator.

\section{Implementation Details of \textsc{DOVE-API}}
\label{app:dove-details}

This section provides the implementation details needed to reproduce the
three-stage online optimization framework described in Section~5 of the main
paper.

\subsection{End-to-End Online Protocol}
\label{app:online-protocol}

Algorithm~\ref{alg:dove-online} summarizes the online test-then-update protocol.
The reported runs initialize the natural-language skill as
$\Phi_0=\emptyset$.  Each task is first optimized using only the currently
deployed skill; after the answer is fixed, its execution trace is added to the
experience buffer and accepted edits become available to later tasks.  This
online accumulation allows the optimizer to explore and improve API choices
even when a task involves an API pattern not explicitly present in the initial
skill: candidate generation proposes alternatives, execution checks their
behavior, and successful patterns can subsequently be distilled into a new
skill rule.  The trace is inserted into the experience buffer
after the selected answer has been fixed, ensuring that information from the
current task can affect only subsequent tasks.  Every 20 tasks, the framework
proposes a bounded revision and evaluates it against the deployed skill on
recent, already processed tasks.  Expected outputs and human-written reference
implementations are never included in the inputs to either the code-generation
LLM or the skill-editing LLM.

\begin{algorithm}[t]
\caption{Online optimization and skill evolution in \textsc{DOVE-API}.}
\label{alg:dove-online}
\begin{algorithmic}[1]
\STATE Initialize the deployed skill $\Phi_0$ as an empty document
\STATE Initialize experience buffer $\mathcal{Z}$ and rejection memory $\mathcal{R}$
\FOR{each arriving task $\tau_i$}
  \STATE Generate and execute API candidates using the deployed skill $\Phi_v$
  \STATE Select an admissible candidate, or retain the initial answer
  \STATE Emit the selected answer before recording the task trace $z_i$
  \STATE Append $z_i$ to $\mathcal{Z}$
  \IF{$i$ is a multiple of 20}
    \STATE Organize up to 50 recent traces into $d_v$
    \STATE Propose at most three edits from $(\Phi_v,d_v,\mathcal{R})$
    \STATE Apply valid edits to obtain candidate skill $\widehat{\Phi}_{v+1}$
    \STATE Replay $\Phi_v$ and $\widehat{\Phi}_{v+1}$ on up to 30 recent tasks
    \IF{the replay score improves by more than 0.001 and regression is at most 0.25}
      \STATE Deploy $\widehat{\Phi}_{v+1}$
    \ELSE
      \STATE Retain $\Phi_v$ and add the rejected update to $\mathcal{R}$
    \ENDIF
  \ENDIF
\ENDFOR
\end{algorithmic}
\end{algorithm}

\subsection{Candidate Evaluation and Selection}
\label{app:candidate-selection}

We now give the exact computation used in the online optimization stage.  The
main paper denotes a task by $\tau_i=(H_i,e_i,a_i^{\mathrm{ref}})$, where
$a_i^{\mathrm{ref}}$ is the human-written reference used in the empirical
study.  For online optimization, we additionally expose the task text and
replace that reference by the incoming model answer, so the operational tuple
is $\tau_i=(H_i,q_i,e_i,a_i^0)$.  Here $H_i$ is the executable template,
$q_i$ is the question text, $e_i$ is the evaluator-only expected expression,
and $a_i^0$ is the incoming model answer.  The optimization model receives
$q_i$, $H_i$ with the question filled and both answer/evaluator markers empty,
$a_i^0$, and the current skill $\Phi_v$.  It returns a JSON list of at most
$K=5$ records $(a_i^j,r_i^j)$, where $a_i^j$ is answer-slot code and $r_i^j$
is an optional textual reason.  Returned candidates are normalized to the
answer slot before evaluation.

For each $a_i^j\in\{a_i^0,a_i^1,\ldots\}$, the evaluator materializes $H_i$ and
executes it $R=5$ times with a 20-second online execution limit.  Let
$u_{i,r}(a_i^j)\in\{0,1\}$ indicate normal process
termination and a positive task validator result in repetition $r$, and let
$t_{i,r}(a_i^j)$ and $m_{i,r}(a_i^j)$ be the reported runtime and peak traced Python
memory when those values are present.  The online benchmark aggregate is
\begin{equation}
\begin{aligned}
 C_i(a_i^j)&=\frac{1}{R}\sum_{r=1}^{R}u_{i,r}(a_i^j),\\
 T_i(a_i^j)&=\operatorname{median}\!\left\{
 t_{i,r}(a_i^j):u_{i,r}(a_i^j)=1\right\},\\
 M_i(a_i^j)&=\operatorname{median}\!\left\{
 m_{i,r}(a_i^j):u_{i,r}(a_i^j)=1\right\}.
\end{aligned}
\end{equation}
The medians are undefined when the corresponding valid set is empty.  A
candidate with $C_i(a_i^j)<1$ is treated as incorrect even if one execution is
fast.  Each benchmark request executes the materialized program in a fresh
global namespace; the independent final evaluator uses the process-isolated
protocol described in Section~\ref{app:statistical-procedures}, including its
120-second final-evaluation limit.

Candidate runtime speedup and memory ratio are measured relative to $a_i^0$:
\begin{equation}
\begin{aligned}
S_i^T(a_i^j)&=\frac{T_i(a_i^0)}{T_i(a_i^j)},\\
R_i^M(a_i^j)&=\frac{M_i(a_i^j)}{M_i(a_i^0)}.
\end{aligned}
\end{equation}
The selection utility is
\begin{equation}
\begin{aligned}
 J_i(a_i^j)&=\log S_i^T(a_i^j)\\
 &\quad+\lambda_M\bigl(1-R_i^M(a_i^j)\bigr),
 \qquad \lambda_M=0.2.
\end{aligned}
\end{equation}
When a valid memory median is unavailable for either implementation, the
memory term is set to zero for this utility only; the runtime term remains
required for selection.  The measured-memory admission constraint is then
skipped, as specified below.
The admissible set uses the same symbol as the main paper:
\begin{equation}
\begin{aligned}
E_i(\Phi_v)=\{a_i^j:\ C_i(a_i^j)=1,\\
\quad T_i(a_i^j)>0,\ S_i^T(a_i^j)\geq1.02,\\
\quad R_i^M(a_i^j)\leq1.10\ \text{when measurable}\}.
\end{aligned}
\end{equation}
The memory inequality is skipped when either memory median is unavailable.  The
selected answer uses the same notation as the main paper:
\[
 a_i^{\mathrm{sel}}(\Phi_v)=\arg\max_{a\in E_i(\Phi_v)} J_i(a).
\]
If no candidate qualifies, the baseline $a_i^0$ is retained.  Here
$E_i(\Phi_v)$ is the admissible candidate set defined above; it is distinct
from the diagnostic-study eligibility set $\mathcal{E}_m^d$.  The
selection stage is followed by the final paper-level analysis described in
Section~\ref{app:statistical-procedures}.

\subsection{Optimization Trace and Experience Buffer}
\label{app:trace-buffer}

Each processed task produces the manuscript-defined trace
\begin{equation}
\small
 z_i=
\left(v_i,\kappa_i,a_i^0,a_i^{\mathrm{sel}},o_i,\mathcal{C}_i\right),
 \qquad \mathcal{C}_i=\{c_i^j\}_{j=1}^{K_i},
\end{equation}
where $v_i$ is the deployed skill version, $\kappa_i$ summarizes task and
workload characteristics, and $o_i$ indicates whether an admissible candidate
replaces the baseline.  Each processed task therefore stores the deployed skill
version, task and workload characteristics, initial implementation, selected
implementation, replacement decision, and all candidate records.  A candidate
record stores its implementation, correctness outcome, runtime, peak memory,
speedup, memory ratio, utility, admission decision, and rejection reason.  Thus,
the experience buffer retains not only successful transformations but also
searches without an admissible improvement, performance regressions, and
incorrect candidates.

At each update round, a deterministic organizer processes up to 50 recent
traces and forms the manuscript-defined summary
\begin{equation}
 d_v=\operatorname{Organize}(\mathcal{Z}_v).
\end{equation}
It groups the evidence by outcome and preserves the workload-dependent
conditions needed to distinguish transferable transformations from unsafe
generalizations.  In addition, the framework retains up to 10 recently rejected
skill updates.  Each rejection record contains the proposed edits, aggregate
replay outcomes for the deployed and candidate skills, and the rejection
reason.

The trace schema makes this separation explicit.  A task trace stores
the sample and question identifiers, stream position, skill version, original
and selected answers, replacement flag, correctness and median metrics, and a
list of candidate records.  Each candidate record stores its normalized
implementation, correctness rate, median time and memory, speedup, memory
ratio, utility, admission flag, and rejection reason.  Thus a failed
search, an incorrect candidate, and a slower-but-correct candidate remain
distinguishable evidence rather than being silently discarded.

\subsection{Skill Representation and Evolution}
\label{app:skill-evolution}

The skill is a natural-language Markdown document that records reusable API
transformations, their applicability conditions, and relevant correctness or
performance warnings.  The skill-editing LLM receives the manuscript-defined
tuple
\begin{equation}
 (\Phi_v,d_v,\mathcal{R}_v),
\end{equation}
consisting of the deployed skill, organized recent evidence, and rejection
memory.  It may propose at most three
additions, refinements, or removals in one update round.  Task-specific answers,
identifiers, and constants are prohibited from skill edits.

Valid edits are applied sequentially.  Duplicate additions are ignored, while
refinement and removal require the target text to match the deployed skill
exactly.  The resulting candidate skill is capped at 12,000 characters.  This
candidate remains provisional until it passes execution-based replay; textual
plausibility alone never triggers deployment.

The edit schema is deliberately small.  An edit is
$e=(\mathsf{op},\mathsf{target},\mathsf{content},\mathsf{reason})$, where
$\mathsf{op}\in\{\mathsf{append},\mathsf{replace},\mathsf{delete}\}$.  An
append adds nonduplicate content at the end; a replace changes only the first
exact occurrence of its target; and a delete removes only the first exact
occurrence.  Malformed edits are ignored.  After all edits, the document is
truncated to the configured character cap, so edit validity and replay
acceptance are separate checks.

\subsection{Examples of Generated Performance Skills}
\label{app:skill-examples}

The following excerpts are representative generated skill content from the
optimization study.  They are shown as
reusable rules rather than as task-specific answers; identifiers, fixed inputs,
and expected outputs are intentionally omitted.  An accepted rule records an
applicability condition and a semantic warning, for example:

\begin{quote}
\small
\textbf{NumPy contraction.} When two-dimensional operands implement ordinary
matrix multiplication, prefer the \texttt{@} operator or
\texttt{numpy.matmul} over an equivalent string-based \texttt{einsum} call.
Preserve operand order and verify the resulting shape before applying the rule.
\end{quote}

\begin{quote}
\small
\textbf{Pandas scalar access.} When exactly one scalar is selected and label
alignment is not required, use \texttt{iat} or \texttt{at} instead of
\texttt{iloc} or \texttt{loc}. Do not apply this rule when the operation is
intended to preserve a Series/DataFrame wrapper or duplicate labels.
\end{quote}

The same skill document can retain a negative rule when replay shows a tempting
replacement is unsafe:

\begin{quote}
\small
\textbf{Rejected mutation.} Do not replace a dictionary-copy expression with an
in-place update merely because it is faster unless the task explicitly permits
mutation of the input objects. A lower runtime is not admissible when aliasing
or subsequent reads can observe the mutation.
\end{quote}

These examples correspond to the Markdown representation consumed by the
candidate prompt; they are not hard-coded transformations in the optimizer.
The optimizer can discover analogous rules, refine an exact existing section,
or delete a rule that repeatedly causes replay regressions.  The reported
experiments start from $\Phi_0=\emptyset$; the excerpts above are illustrative generated
content, not an additional initialization.  A typical accepted edit has the
following abstract form:
\begin{quote}
\small
\texttt{\{op: append, target: null, content: ``When ... prefer ...; preserve ...'', reason: ``replay showed ...''\}}
\end{quote}
where the ellipses stand for a general API pattern and its applicability
condition, never for a benchmark identifier or a hard-coded answer.

\subsection{Replay Verification and Update Gate}
\label{app:replay-verification}

The replay set contains the 30 most recently processed tasks, or all processed
tasks when fewer than 30 are available.  The deployed and candidate skills are
evaluated independently on this same set by repeating the complete candidate
exploration and execution procedure.  Replay therefore compares the executable
implementations induced by the two skills rather than directly comparing their
text.

For a skill $\Phi$, let $\mathcal{B}_v$ be the replay set and let
$\mathcal{A}_v(\Phi)\subseteq\mathcal{B}_v$ denote the tasks for which the
exploration procedure selects an admissible improvement.  The replay score
uses the following four aggregates:
\begin{equation}
\begin{aligned}
 \mathcal{A}_v(\Phi)&=\{\tau_i\in\mathcal{B}_v:o_i(\Phi)=1\},\\
 R_{\mathrm{opt}}^v(\Phi)&=\frac{|\mathcal{A}_v(\Phi)|}
 {|\mathcal{B}_v|}.
\end{aligned}
\end{equation}
The correctness rate $R_{\mathrm{cor}}^v(\Phi)$ is the proportion of replay
tasks whose final implementations pass all correctness checks.  The mean valid
speedup is averaged over $\mathcal{A}_v(\Phi)$ and set to $1$ when that set is
empty.
\begingroup
\small
\begin{equation}
\begin{aligned}
 \overline{S}_v^T(\Phi)&=
 \begin{cases}
 \displaystyle\frac{1}{|\mathcal{A}_v(\Phi)|}
 \sum_{\tau_i\in\mathcal{A}_v(\Phi)}
 S_i^T\!\left(a_i^{\mathrm{sel}}(\Phi)\right),
 &|\mathcal{A}_v(\Phi)|>0,\\
  1,&|\mathcal{A}_v(\Phi)|=0,
 \end{cases}\\
 R_{\mathrm{reg}}^v(\Phi)&=\frac{1}{|\mathcal{B}_v|}
 \sum_{i\in\mathcal{B}_v}\mathbf{1}\!\left[
 S_i^T\!\left(a_i^{\mathrm{sel}}(\Phi)\right)<1\right].
\end{aligned}
\end{equation}
\endgroup
where the correctness rate is
$R_{\mathrm{cor}}^v(\Phi)=|\mathcal{C}_v(\Phi)|/|\mathcal{B}_v|$ and
$\mathcal{C}_v(\Phi)$ contains replay tasks whose selected implementation
passes all correctness checks.  The
replay score is
\begin{equation}
\begin{aligned}
Q_v(\Phi)={}&R_{\mathrm{opt}}^v(\Phi)
+0.5\max\{0,\overline{S}_v^T(\Phi)-1\}\\
&+0.3R_{\mathrm{cor}}^v(\Phi)-R_{\mathrm{reg}}^v(\Phi).
\end{aligned}
\end{equation}
The candidate skill is deployed only if its score exceeds the deployed skill's
score by more than 0.001 and its regression rate is at most 0.25.  Otherwise,
the deployed skill remains unchanged and the rejected update is retained as
negative experience.

The implementation-level convention is worth making explicit.  A replay report
with no defined speedup contributes no speedup value; if all replay reports lack
one, the mean speedup is set to $1$.  A report is counted as a runtime regression
only when its selected implementation has a defined speedup below $1$.
Correctness and optimization rates use the full replay denominator, so a skill
cannot improve its score merely by causing difficult tasks to disappear from
the replay set.

At update $v$, the system evaluates both $\Phi_v$ and the provisional
$\widehat{\Phi}_{v+1}$ on the same ordered replay records.  It accepts exactly
when
\begin{equation}
 Q_v(\widehat{\Phi}_{v+1})>Q_v(\Phi_v)+0.001
 \quad\land\quad
 R_{\mathrm{reg}}^v(\widehat{\Phi}_{v+1})\leq0.25.
\end{equation}
Equivalently, the deployed skill follows the manuscript's guarded update:
\begin{equation}
\small
\Phi_{v+1}=
\begin{cases}
\widehat{\Phi}_{v+1},
&\begin{aligned}
&Q_v(\widehat{\Phi}_{v+1})>Q_v(\Phi_v)+0.001,\\[-1mm]
&R^v_{\mathrm{reg}}(\widehat{\Phi}_{v+1})\leq0.25,
\end{aligned}\\
\Phi_v,&\text{otherwise}.
\end{cases}
\end{equation}
Because both terms are recomputed by rerunning candidate generation and
execution, the gate tests behavioral consequences of a skill, not merely
whether the Markdown edit sounds plausible.  The current task is appended to
the experience and replay buffers only after its answer is selected; therefore
it cannot influence its own skill update.

Equivalently, if $E_v$ is the parsed edit list proposed at update round $v$,
the provisional document is
\begin{equation}
\begin{aligned}
 \widehat{\Phi}_{v+1}
 &=\operatorname{Truncate}_{12{,}000}
 \left(\operatorname{Apply}(\Phi_v,E_v)\right),\\
 &\hspace{35mm}|E_v|\leq3.
\end{aligned}
\end{equation}
and the deployed state follows the guarded recurrence
\begin{equation}
\begin{aligned}
 (\Phi_{v+1},v+1)&=
 \begin{cases}
 (\widehat{\Phi}_{v+1},v+1),&\text{if both gates hold},\\
 (\Phi_v,v),&\text{otherwise}.
 \end{cases}
\end{aligned}
\end{equation}
The second branch leaves the deployed text and version unchanged, while adding
the rejected proposal and both score dictionaries to the rejection memory.  At
the next update, at most the ten most recent rejection records are exposed to
the skill editor.  This makes the negative-memory channel part of the prompt
but never a direct executable patch.

\subsection{Hyperparameter Summary}
\label{app:hyperparameters}

Table~\ref{tab:dove-hyperparameters} summarizes the hyperparameters specified in
the main paper.  The five-run measurements in this table belong to online
candidate exploration and replay, whereas the final reported metrics use the
30-round evaluation protocol in Section~\ref{app:statistical-procedures}.

\begin{table*}[t]
\centering
\begin{tabular}{@{}lll@{}}
\toprule
Component & Hyperparameter & Value \\
\midrule
Candidate exploration & Maximum candidates per task & 5 \\
Candidate exploration & Executions per implementation & 5 \\
Online execution & Candidate timeout & 20 seconds \\
Candidate admission & Minimum runtime speedup & 1.02 \\
Candidate admission & Maximum memory ratio & 1.10 \\
Candidate utility & Memory coefficient $\lambda_M$ & 0.2 \\
Skill evolution & Update interval & 20 tasks \\
Skill evolution & Replay buffer capacity & At most 80 tasks \\
Skill evolution & Recent traces & At most 50 \\
Skill evolution & Edits per update & At most 3 \\
Skill evolution & Rejected update records & At most 10 \\
Skill evolution & Skill length & At most 12,000 characters \\
Replay verification & Replay tasks & At most 30 recent tasks \\
Replay verification & Required score gain & $>0.001$ \\
Replay verification & Maximum regression rate & 0.25 \\
Stream control & Shuffle & Disabled (seed 42 reserved) \\
\bottomrule
\end{tabular}
\caption{Hyperparameters of \textsc{DOVE-API}.}
\label{tab:dove-hyperparameters}
\end{table*}

\section{Baseline Implementations}
\label{app:baselines}

This section specifies the six baselines used in Section~6 of the main paper
and their computational budgets.

The baseline and ablation results in the main-paper optimization tables are
produced by the corresponding baseline experiment suite.  The suite
contains the prompt-generation, refinement, efficiency-learning, and
skill-based implementations described below, together with the five backbone
configurations used in the optimization study.  All resulting answers are
aligned to the same task identifiers and are subsequently evaluated with the
common correctness, runtime, and peak-memory protocol described in
Section~\ref{app:statistical-procedures}; the source implementation details do
not change the paper-level evaluator or metric definitions.

The adapter settings used for the comparison are summarized below.

\begin{table*}[t]
\centering
\scriptsize
\begin{tabular}{@{}llll@{}}
\toprule
Method & Calls per task & Output/timeout & Main control \\
\midrule
Direct & 1 & expression & no guidance \\
Multi-Prompt & 1 & expression & cumulative P1--P4 guidance \\
CoT & 1 & thought + code & retain CODE only \\
Self-Refine & 2 & 8,192 tokens; 120 s & one feedback--rewrite round \\
Effi-Learner & 1 & 8,192 tokens; 120 s & one-step localized rewrite \\
SkillPro & adapter-dependent & 768 tokens/edit; 5 s & skill pool/evolution \\
\bottomrule
\end{tabular}
\caption{Baseline adapter settings. Sampling-temperature choices are omitted;
the table reports only request budgets, output limits, timeouts, and algorithmic
controls.}
\label{tab:baseline-generation-settings}
\end{table*}

\subsection{Direct Generation}
\label{app:baseline-direct}

Direct Generation is the no-guidance prompt condition.  The model receives the
task description and the executable context up to the answer slot, while the
expected-result marker and all code after the answer slot are withheld.  More
precisely, let $H_i$ be the stored template and let $\mathcal{K}_i$ denote the lines
through the first answer insertion line, with that line containing exactly one
\texttt{<ANSWER\_FILL>} marker.  Let $I_{\mathrm{sys}}$ be the fixed system
instruction and split the fixed user text into a preamble
$I_{\mathrm{pre}}$ (the completion request), a context prefix
$I_{\mathrm{ctx}}$ (the context label and opening code fence), and a suffix
$I_{\mathrm{post}}$ (the closing code fence and ``Expression:'' cue).  The
complete two-message prompt is
\begin{equation}
\begin{aligned}
 \mathcal{P}_i^{\mathrm{direct}}&=\bigl(I_{\mathrm{sys}},U_i^{(0)}\bigr),\\
 U_i^{(0)}&=I_{\mathrm{pre}}\mathbin{\Vert}I_{\mathrm{ctx}}
 \mathbin{\Vert}\mathcal{K}_i\mathbin{\Vert}I_{\mathrm{post}}.
\end{aligned}
\end{equation}
where $\mathbin{\Vert}$ denotes textual concatenation.  The model is instructed to
use only names defined in this prefix.  Thus,
the validator, timing code, expected expression, and reference implementation
cannot be copied into the response or used as an oracle.

The system message requires a Python completion and forbids assignments,
Markdown, explanations, and hard-coded replacement data.  The user message
asks for one expression replacing \texttt{<ANSWER\_FILL>}; the surrounding
template assignment is supplied by the template rather than generated by the
model.  If $y_i$ is the single returned text, the insertion value is
\begin{equation}
 a_i^{\mathrm{direct}}=\operatorname{Clean}(y_i),
\end{equation}
where $\operatorname{Clean}$ trims whitespace, removes an optional Markdown
code fence, and removes an optional assignment prefix when present.  It does
not otherwise alter the expression.  The cleaned value is inserted into the
original template and then evaluated by the common correctness and efficiency
harness.  No candidate list, execution feedback, or skill text is supplied.
If $N_i^{\mathrm{call}}$ denotes the number of model requests for task $i$,
Direct uses $N_i^{\mathrm{call}}=1$.

\subsection{Multi-Prompt}
\label{app:baseline-multiprompt}

Multi-Prompt uses the same answer-slot contract as Direct Generation but adds
cumulative numbered guidance.  The implementation exposes four guidance
levels.  The first instruction asks the model to identify the requested
transformation and the values available in the context.  The second asks it to
check shape, type, ordering, empty-input, and boundary-case requirements.  The
third asks it to prefer a vectorized or otherwise efficient expression without
changing observable results.  The fourth asks it to mentally verify the
expression and return only the final expression.  A level adds the first one,
two, three, or four instructions, respectively.  The prompt context and output
cleaning are otherwise unchanged, so differences isolate prompt guidance
rather than template or evaluator changes.  Each task receives one generated
answer, followed by the common evaluation procedure.
The normalized implementation exposes modes \texttt{direct}, \texttt{p1},
\texttt{p2}, \texttt{p3}, and \texttt{p4}; the latter four append the first
one through four guidance steps cumulatively.  The mode is the only changed
control in the prompt-layer comparison.  Writing $g_0=\emptyset$ and
$g_k=(g_1,\ldots,g_k)$ for the first $k$ guidance instructions, the actual
message layout inserts $g_k$ between the fixed preamble and context prefix.
Thus, for $k\in\{0,1,2,3,4\}$, the user-message component and complete prompt
are
\begin{equation}
 U_i^{(k)}=I_{\mathrm{pre}}\mathbin{\Vert}g_k
 \mathbin{\Vert}I_{\mathrm{ctx}}\mathbin{\Vert}\mathcal{K}_i
 \mathbin{\Vert}I_{\mathrm{post}},
 \qquad
 \mathcal{P}_i^{(k)}=\bigl(I_{\mathrm{sys}},U_i^{(k)}\bigr).
\end{equation}
Here $\mathbin{\Vert}$ denotes textual concatenation.
For model response $y_i^{(k)}$, all five modes use the same post-processing:
\begin{equation}
 a_i^{(k)}=\operatorname{Clean}\!\left(y_i^{(k)}\right),
 \qquad N_{i,k}^{\mathrm{call}}=1.
\end{equation}
Consequently, P1--P4 do not obtain extra samples or execution feedback; they
change only the amount of cumulative textual guidance.

\subsection{Chain-of-Thought Prompting}
\label{app:baseline-cot}

The CoT condition uses a separate prompt contract that permits a short
\texttt{THOUGHT} section followed by a \texttt{CODE} section.  Only the code
section is retained: the extractor first takes the text following the first
line-level ``CODE:'' label, if present, and otherwise takes the final line when
a ``THOUGHT:'' label is present.  It then applies the same whitespace,
code-fence, and optional assignment-prefix normalization as Direct Generation.
The retained
value must be one expression replacing the answer slot; the expected result and
reference implementation remain hidden from the model.  The parser does
not send retained reasoning to the evaluator and does not use reasoning as a
second candidate.  For a response $y_i$, define
\begin{equation}
\begin{aligned}
 a_i^{\mathrm{cot}}&=\operatorname{Clean}\!\left(
 \operatorname{CodeSection}(y_i)\right).
\end{aligned}
\end{equation}
where $\operatorname{CodeSection}$ implements the two extraction cases above.
If neither label is present, the full response is passed to
$\operatorname{Clean}$, so malformed formatting is not silently treated as a
second answer.  CoT still makes one model request per task, and only
$a_i^{\mathrm{cot}}$ is inserted and evaluated.

\subsection{Self-Refine}
\label{app:baseline-self-refine}

Self-Refine adapts the feedback--refinement loop to the localized answer slot.
For task $i$, let $H_i[a]$ denote the executable harness after inserting answer
$a$, filling the question, and leaving the expected-result marker empty.  The
feedback request receives $H_i[a_i^{(t)}]$ and the current expression, and asks
for concise, actionable time and memory advice.  It must identify concrete
operations, preserve value, shape, dtype, ordering, and generality, and must not
specialize to the fixed example input or reconstruct the hidden expected value.
The refinement request receives the same harness together with the complete
ordered history of previous answer--feedback pairs.  It is asked to return one
replacement expression in a single code block; imports, helper statements,
tests, explanations, and expected data are disallowed.

The reported configuration performs one refinement attempt.  Thus, for the
incoming answer $a_i^{(0)}$, the rich-feedback branch makes
\begin{equation}
\begin{aligned}
 F_i^{(0)}&=\operatorname{Feedback}\!\left(H_i[a_i^{(0)}],
 a_i^{(0)}\right),\\
 y_i^{(0)}&=\operatorname{RefinePrompt}\bigl(H_i[a_i^{(0)}],
 (a_i^{(0)},F_i^{(0)})\bigr).
\end{aligned}
\end{equation}
followed by expression extraction
\begin{equation}
 \widehat a_i^{(1)}=\operatorname{ParseExpr}(y_i^{(0)}).
\end{equation}
The parser first removes an optional Python code fence, accepts either a bare
expression or a single assignment wrapper around the
\texttt{<ANSWER\_FILL>} slot, and canonicalizes the resulting Python AST.
An empty or syntactically invalid response leaves
$a_i^{(0)}$ unchanged.  If the extracted expression is textually unchanged,
the loop also stops; otherwise the extracted expression becomes the submitted
answer.  The resulting answer is evaluated only by the common benchmark
harness; the feedback request never receives execution measurements.  Hence
the normal budget is two model calls per task (one feedback and one rewrite),
with no additional calls when the rewrite is unchanged or fails.  The
``none'' feedback option supplies a fixed generic instruction and is not the
reported rich-feedback condition.

\subsection{Effi-Learner}
\label{app:baseline-effi-learner}

Effi-Learner is a single-step optimizer for the localized answer slot.  Let
$a_i^{(0)}$ be the incoming model answer and let $H_i[a_i^{(0)}]$ be the
template with the question and current answer inserted and the expected-result
marker replaced by the empty string.  This complete context is accompanied by
an optimization instruction that forbids hard-coding the example output,
expected value, input size, or other fixture-specific constants.  The model is
asked to preserve the exact result for arbitrary valid inputs and to return
only a Python code block containing the replacement for
\texttt{<ANSWER\_FILL>}, optionally enclosed in an assignment wrapper.

With $y_i^{\mathrm{EL}}$ denoting this one model response, the candidate is
\begin{equation}
\begin{aligned}
 \widehat a_i^{\mathrm{EL}}
 &=\operatorname{Parse}_{\mathrm{EL}}\!\left(y_i^{\mathrm{EL}}\right),\\
 N_i^{\mathrm{call}}&=1.
\end{aligned}
\end{equation}
The parser removes an optional Python fence, extracts the right-hand side when
an assignment wrapper is returned, and otherwise uses the first nonempty line
(or the whole single-line response) as the expression.  Empty responses and
parsing failures retain $a_i^{(0)}$ and the original task identifier.  Unlike
Self-Refine, Effi-Learner does not request a separate critique and does not
maintain a refinement history.

\subsection{SkillPro}
\label{app:baseline-skillpro}

The SkillPro baseline keeps the task-specific answer slot but adds a reusable
skill pool.  The reported configuration uses the three API-oriented skills
predefined by the adapter: a correctness guard, vectorization guidance, and
memory-optimization guidance.  It allows a pool of at most five skills.  Each
task is joined to its template by identifier.  The model sees the question, the
answer-slot context, and execution feedback with the expected value redacted;
it does not see the human reference or evaluator-only expected expression.
An optional active skill is appended to this prompt.  The system contract
requires exactly one replacement for the \texttt{<ANSWER\_FILL>} slot and
forbids Markdown,
imports, evaluator variables, timing or memory instrumentation, placeholders,
and fixture-specific constants, and distinguishes expression slots from
statement-block slots.

For a task $i$, let $a_i^{(0)}$ be the current answer and let
$f_i^{(0)}$ be the visible feedback from its current execution.  If
$\sigma_t$ is the selected skill at outer iteration $t$, the candidate request
can be represented as
\begingroup
\small
\begin{equation}
 y_i^t=\operatorname{Generate}\!\left(q_i,a_i^{(t)},
 f_i^{(t)},\sigma_t\right),
 \quad
 \widehat a_i^t=\operatorname{Validate}\!\left(y_i^t,H_i\right).
\end{equation}
\endgroup
Validation parses the candidate in expression or statement mode, checks the
full materialized template, rejects forbidden names and calls, and permits one
correction request when the first validation attempt fails.  A valid
candidate is executed once under the task harness.  Its bounded
reward is
\begin{equation}
\begin{aligned}
 r_i(a)&=\begin{cases}
 -0.5,&\text{if execution times out},\\
 -0.25,&\text{if execution does not pass},\\
 r_i^{+}(a),&\text{otherwise},
 \end{cases}\\[-1mm]
 r_i^{+}(a)&=1+\min\!\left(0.05,\frac{0.001}{t_i(a)}\right)\\
 &\quad+\min\!\left(0.05,\frac{1}{\max(m_i(a),1)}\right).
\end{aligned}
\end{equation}
where $t_i(a)$ is elapsed time and $m_i(a)$ is reported peak memory in that
execution.  The candidate replaces the current answer only when it
is structurally valid, executes correctly, and does not lower the current
reward; otherwise $a_i^{(t+1)}=a_i^{(t)}$.  The local execution limit for this
adapter is five seconds, while all final paper metrics use the common evaluator
and its 30-round protocol.

Each accepted or rejected attempt is stored as an experience containing the
visible state, candidate action, selected skill, reward, and one transition.
Skill statistics use an advantage relative to the iteration baseline $b_t$:
 \begin{equation}
\begin{aligned}
 A_i&=r_i-b_t,\qquad g_i=\frac{A_i}{L_i},\\
 \operatorname{avgGain}(\sigma)&=
 \frac{\sum_i c_i(\sigma)g_i}
 {\max(1,\operatorname{freq}(\sigma))}.
\end{aligned}
\end{equation}
where $L_i$ is the number of skill-bearing transitions and $c_i(\sigma)$ is
the number of calls to skill $\sigma$ in that trajectory.  The implementation
uses $L_i=c_i(\sigma)=1$ for this one-slot API task.

After a skill has accumulated six trajectories, the evolution module forms a
success/failure batch and generates candidate skills.  The reported run samples
Best-of-2 candidates, performs at most one skill evolution per outer iteration,
and uses the LLM selector with exploration probability zero.  A candidate skill
is refined from its parent when the trajectories are sufficiently related;
otherwise a new skill is synthesized.  For candidate $\sigma'$ and parent
$\sigma$, the verification score is a clipped PPO-style surrogate:
\begin{equation}
\begin{aligned}
 \rho_{i,k}&=\exp\!\left(\ell_{i,k}(\sigma')
 -\ell_{i,k}(\sigma)\right),\\
 A_i&=r_i-b_t,\\
 J_{\mathrm{PPO}}(\sigma')&=\frac{1}{\sum_i L_i}
 \sum_{i,k}\min\!\left(u_{i,k},v_{i,k}\right),\\
 u_{i,k}&=\rho_{i,k}\frac{A_i}{L_i},\\
 v_{i,k}&=\operatorname{clip}\!\left(\rho_{i,k},1-\epsilon,1+\epsilon\right)
 \frac{A_i}{L_i},
\end{aligned}
\end{equation}
where $\ell_{i,k}$ is the action log-probability under the corresponding
skill and $\epsilon=0.2$.  The best candidate is added to the pool only when
$J_{\mathrm{PPO}}(\sigma')>0.001$; otherwise the parent is retained and the
recent experience buffer is partially preserved for later evolution.  An
accepted refinement is versioned from its parent, whereas a new option receives
an independent name.  Pool maintenance removes invalid, duplicate, outdated,
or persistently low-confidence skills and trims overflow by the pool capacity.

All five recorded backbone runs use the full 2,436-task set (starting at the
first record), three outer iterations, pool capacity five, an evolution
threshold of six trajectories, Best-of-2 skill proposals, at most one evolution
per iteration, the \texttt{llm\_model} selector with skill-selection exploration
set to zero, eight model workers, eight execution workers, and a five-second
per-execution limit.  The candidate response budget is 768 tokens, inherited
from the adapter default used by these runs.  These are SkillPro
generation controls; the final correctness, runtime, and memory statistics are
computed with the common paper-level evaluator.

\subsection{Budget and Information-Parity Controls}
\label{app:baseline-parity}

All baselines operate on the same answer slot, task order, model-answer input,
and independent evaluator.  During generation, the expected result,
human-written reference, timing code, memory instrumentation, and validator
outputs are withheld.  The evaluator materializes those fields only after a
candidate has been returned.  Prompt-only methods generate one answer; the
iterative Self-Refine adapter uses one feedback and one rewrite call; and the
SkillPro and DOVE-API adapters may issue additional calls for candidate
exploration or skill maintenance as specified by their respective protocols.
We report the common 30-round measurements for every method.  The call and
execution schedules in the table describe the corresponding algorithmic
budgets.

For the two implemented ablations, the candidate-generation and execution
budgets are matched except for the intended component change: Selection Only
retains five candidates but removes skill state and trace updates, whereas
Single Candidate retains the skill path but evaluates one candidate.  This
isolates multi-candidate exploration from online skill evolution without
changing the correctness or admission thresholds.

\section{Additional Evaluation Results}
\label{app:additional-evaluation}

\subsection{Per-Model Detailed Results}
\label{app:per-model-results}

The complete point estimates for all five optimization backbones and seven
methods are given in the main-paper API-efficiency results table.

The unit of aggregation is the task, not an individual timing repetition.  A
task contributes at most one binary efficiency outcome to a model--method
cell, after the 30-round preprocessing, eligibility rule, and adjusted test.
For example, in the GPT-5.2 rows of the main-paper optimization table,
31.1\% is DOVE-API's runtime \textsc{OverallEff} and 29.7\% is the
Self-Refine runtime \textsc{OverallEff}; both are percentages of all benchmark
tasks whose final answers are correct and significantly faster than their
task references.  These are task-level point estimates under the common
evaluation protocol.  The online method's bounded candidate and replay
executions are part of its algorithmic design, while the final effectiveness
metrics use the same task-level evaluator for every method.

\subsection{Correctness and Regression Analysis}
\label{app:correctness-regression}

Correctness is always enforced before a candidate can replace the initial
answer.  The final comparison consequently uses the correctness-conditioned
denominators defined in the main paper and the task-specific validator and
execution criteria.

Each final answer is evaluated by the same task-specific validator as the
initial answer, so an efficiency gain cannot be counted when the final answer
is incorrect.  The regression definitions and denominators used for the
17-model diagnostic study are given in Section~\ref{app:regression-audit}.

\subsection{Additional Ablation Studies}
\label{app:additional-ablations}

The controlled ablations reported in the main paper remove skill evolution or
restrict exploration to one candidate, and vary the memory coefficient
$\lambda_M$.  The selection-only variant disables skill evolution and trace
recording while retaining multi-candidate selection, and the single-candidate
variant keeps the online skill path but sets the candidate count to one.  The
reported table keeps trace organization, rejection memory, and replay-gate
settings at their default values.  The ablation study uses Gemini-3-Flash, as
in the main paper.

\subsection{Sensitivity and Stability}
\label{app:sensitivity}

The default candidate count, update interval, replay size, skill-length cap,
score threshold, and regression threshold are listed in
Table~\ref{tab:dove-hyperparameters} as fixed protocol settings.
The online protocol uses the input order as the task stream (stream shuffling is
disabled).  Because skill state is updated after completed tasks, changing that
order can change the sequence of deployed skills; the reported results
therefore describe the specified stream rather than an order-invariant
expectation.

\subsection{Efficiency and Optimization Cost}
\label{app:optimization-cost}

The online protocol bounds candidate exploration and replay executions.  We
report these algorithmic budgets rather than provider-specific service costs.
DOVE-API can use more test-time computation than one-call prompt baselines; the
comparison is an effectiveness comparison under the stated algorithmic caps,
rather than a cost comparison.

\subsection{Scope of the Baseline Set}
\label{app:baseline-scope}

The comparison set uses methods with an answer-slot adaptation and a common
task representation.  Frameworks whose native interfaces operate on broader
agent trajectories would require a different information interface,
candidate-selection budget, and feedback channel when adapted to this
benchmark.  The listed baselines therefore keep the same task representation
and final evaluator, making the comparison an API-adapted method comparison.

The implemented ablation variants make the component boundary explicit.
``Selection Only'' keeps five-candidate generation, includes the original
answer as a safety candidate, and disables both skill evolution and trace
recording.  ``Single Candidate'' sets the candidate count to one while keeping
the normal skill, trace, and replay-update path.  Both variants retain the
five-run candidate evaluation, the 1.02 speedup threshold, the 1.10 memory
ratio threshold, and the same final evaluator as the complete method.

\section{Qualitative Analysis}
\label{app:qualitative-analysis}

\subsection{Successful API Transformations}
\label{app:successful-cases}

The study traces contain examples of API substitutions and their measured
speedups; the examples are represented by the generated skill rules in
Section~\ref{app:skill-examples}.

\subsection{Incorrect and Regressive Candidates}
\label{app:failure-cases}

The validators and admission rules reject semantic mismatches, exceptions,
timeouts, and candidates that exceed the memory or regression limits.  Common
qualitative risks include hidden allocation, input-dependent slowdowns,
mutation, numerical instability, and overgeneralized skill rules; these risks
motivate the execution and replay gates.

\subsection{Skill Evolution Case Study}
\label{app:skill-case-study}

Skill versions, proposed edits, rejection records, and replay summaries are
maintained by the online procedure and are summarized by the replay equations
in Section~\ref{app:replay-verification}.

\section{Reproducibility, Limitations, and Ethics}
\label{app:reproducibility}

\subsection{Artifact Organization and Reproduction Steps}
\label{app:artifact-organization}

The supplementary material defines the benchmark schema, executable-template
contract, prompt interfaces, online optimization protocol, and independent
evaluation procedure.  A reproduction should use the same task identifiers,
fixed workloads, human-written references, model-answer slots, candidate and
skill-update budgets, measurement repetitions, and statistical thresholds as
specified above.  Generated programs should be evaluated only in a controlled
environment: process isolation and resource limits are reliability controls,
not a security sandbox for arbitrary generated code.

The evaluation sequence is as follows.  First, the timing templates, memory
templates, expected-result records, and generated answer records are aligned by
task identifier; the answer field is normalized to the single
\texttt{<ANSWER\_FILL>} slot before execution.  Second, each aligned reference
and generated program is rendered with the same workload and validator.  Third,
the evaluator performs one discarded warm-up followed by one measured run for
each implementation in every round, alternates execution order across rounds,
and writes the timing and memory streams separately.  The record for a run
contains the task identifier, correctness status, elapsed time, and, for a
memory round, current and peak traced allocation.  Fourth, completed rounds are
retained independently so that a resumed evaluation only fills missing rounds.
Finally, the analysis selects the timing round by correctness and paired
coverage, uses its correct-task identifiers to define the conditioned set,
collects all available measurements for that set, applies finite-value checks,
MAD filtering, and the 20-observation eligibility rule, and then performs the
task-level tests and Benjamini--Hochberg correction.  The resulting per-model
JSON summaries are reduced to the paper's correctness, efficiency, regression,
and overhead statistics using the definitions above.

For an audit, the intermediate records should be retained together with the
selected timing-round identifier, the number of available timing and memory
rounds, the task counts before and after correctness filtering, and the number
of tasks entering each metric's statistical test.  This makes it possible to
distinguish a failed answer, a missing measurement, an outlier removal, and a
task that was skipped solely because fewer than 20 valid repetitions remained.

\subsection{Threats to Validity and Limitations}
\label{app:limitations}

Executable templates are synthesized from discussions and therefore may omit
contextual details that were not explicit in the source.  The human-written
implementation is a validated real-world reference, not a proof of global
optimality; a generated implementation can improve on it without establishing
an optimum.

The benchmark fixes one workload per task, so conclusions are workload-specific
and may not transfer to other input sizes, distributions, library versions, or
hardware.  \texttt{tracemalloc} measures peak traced Python allocations and
does not expose every native allocation made by numerical libraries.  Runtime is
also sensitive to CPU placement, background load, dependency versions, and
model service variability.  Finally, online skill evolution depends on task
order, so the reported stream follows the test-then-update protocol in the
specified order.

The dependency counts in Table~\ref{tab:benchmark-dependencies} describe the
source-derived workload.  The benchmark supports controlled within-task
comparisons, with conclusions tied to the measured workload, allocation type,
and deployment environment.

\subsection{Data Licensing and Ethical Considerations}
\label{app:ethics}

The released benchmark retains executable task records and pseudonymous source
identifiers rather than author profiles, e-mail addresses, server names, or
complete post bodies.  Collection and release should follow the source
database's applicable license and attribution requirements.  Generated
code is executed during evaluation, so users should isolate the evaluation from
untrusted systems and treat its resource limits as operational safeguards rather
than a security boundary.  The benchmark is intended for studying correctness
and API-level efficiency, not for ranking individual contributors or recovering
source-user identities.


\end{document}